\documentclass[acmlarge,nonacm]{acmart}

\usepackage{booktabs}
\usepackage{multirow}
\usepackage{tabularx}
\usepackage{subcaption}
\usepackage{xcolor}
\usepackage{amsmath,amsfonts,amssymb}
\usepackage{placeins}
\usepackage{needspace}
\usepackage{makecell}

\begin{document}

\title{microHAR: Pushing the Limits of Human Activity Recognition with Under 5K Parameters}

\author{Haolin Yang}
\email{haoliny@bu.edu}
\affiliation{%
  \institution{Boston University}
  \city{Boston}
  \state{Massachusetts}
  \country{USA}
}

\author{Gaston Longhitano}
\email{longhitano@usc.edu}
\affiliation{%
  \institution{University of Southern California}
  \city{Los Angeles}
  \state{California}
  \country{USA}
}

\author{Qifu Wen}
\affiliation{%
  \institution{Boston University}
  \city{Boston}
  \state{Massachusetts}
  \country{USA}
}

\author{Chinmayee Raman}
\affiliation{%
  \institution{Boston University}
  \city{Boston}
  \state{Massachusetts}
  \country{USA}
}
\author{Mehdi Hosseinzadeh}
\affiliation{%
  \institution{School of Engineering \& Technology, Duy Tan University}
  \city{Da Nang}
  \country{Vietnam}
}

\author{Reza Rawassizadeh}
\email{rezar@bu.edu}
\affiliation{%
  \institution{Boston University}
  \city{Boston}
  \state{Massachusetts}
  \country{USA}
}

\begin{abstract}

Human activity recognition (HAR) on mobile and wearable devices requires balancing recognition performance against model size and inference energy. We introduce \emph{microHAR}, a compact HAR family that combines a residual depthwise-separable CNN with a lightweight Transformer and uses Piecewise Aggregate Approximation in its input-compressed variants. We evaluate nine baseline implementations derived from published architectures and explore approximately 30 custom variants on UCI HAR. The main comparisons use a uniform training protocol. We estimate inference energy from battery telemetry on a Samsung Galaxy S9 phone and a TicWatch S2 smartwatch. On UCI HAR, microHAR Lite-2F achieves mean weighted F1 of 0.9469 across five seeds with 3.5K parameters---approximately $1/120$ the parameter count of our MLP-Mixer baseline, with a 1.19-percentage-point reduction in mean weighted F1. It requires 84K multiply-accumulate operations per window and records the lowest mean battery-telemetry energy estimate among the evaluated models on both devices: 456~$\mu$J per inference on the phone and 606~$\mu$J on the smartwatch. Lite-2B achieves a mean weighted F1 of 0.9503 across five seeds with 4.2K parameters. The PAA variant achieves mean weighted F1 of 0.9575 with 9.5K parameters, compared with 0.9588 for MLP-Mixer. On the 12-activity PAMAP2 Protocol task, microHAR PAA achieves the highest observed mean weighted F1 of 0.8252 among the nine selected models; rankings change on the six-activity subset. All model implementations, the multi-trial energy profiler, and the benchmarking applications are available as open source at \url{https://github.com/Resource-Efficient-AI-Lab/microHAR}.

\end{abstract}

\ccsdesc[500]{Human-centered computing~Ubiquitous and mobile computing systems and tools}
\ccsdesc[300]{Computing methodologies~Machine learning}

\keywords{Human Activity Recognition, On-device Inference, Energy Benchmarking, Lightweight Neural Networks, Mobile, Wearable}
\maketitle

\section{Introduction}
\label{sec:intro}

Phones and wearables provide motion-classification interfaces for applications that repeatedly infer user activity~\cite{apple_cmmotionactivity, google_detectedactivity}. Energy efficiency is an established concern in wearable computing~\cite{rawassizadeh2014wearables, odsearch} and sensor-based HAR~\cite{Contoli2024Energy}. Parameter count and arithmetic workload describe aspects of deployment cost, but hardware measurements are needed to determine the energy consumed by a particular model and runtime.

These constraints motivate HAR models that reduce parameter count and inference cost while retaining recognition performance. Our objective is to extend the available trade-offs toward smaller, lower-energy configurations. We evaluate how much model size and computational workload can be reduced, quantify the accompanying change in weighted F1, and measure inference energy on a phone and a smartwatch.

Driven by these energy and memory constraints, we introduce \emph{microHAR}, a family of compact HAR architectures combining a shallow convolutional front end with Transformer-based temporal aggregation. On UCI HAR~\cite{anguita2013public}, its PAA-based variants provide measured energy--weighted F1 trade-offs at small parameter budgets. The Lite-2F configuration achieves the lowest measured mean inference energy among the evaluated models on both test devices. We also evaluate selected variants on PAMAP2~\cite{PAMAP2} to examine their recognition performance with different subjects, sensor placements, and activity sets (Section~\ref{subsec:pamap2}).

\begin{figure}[t]
\centering
\includegraphics[width=\textwidth]{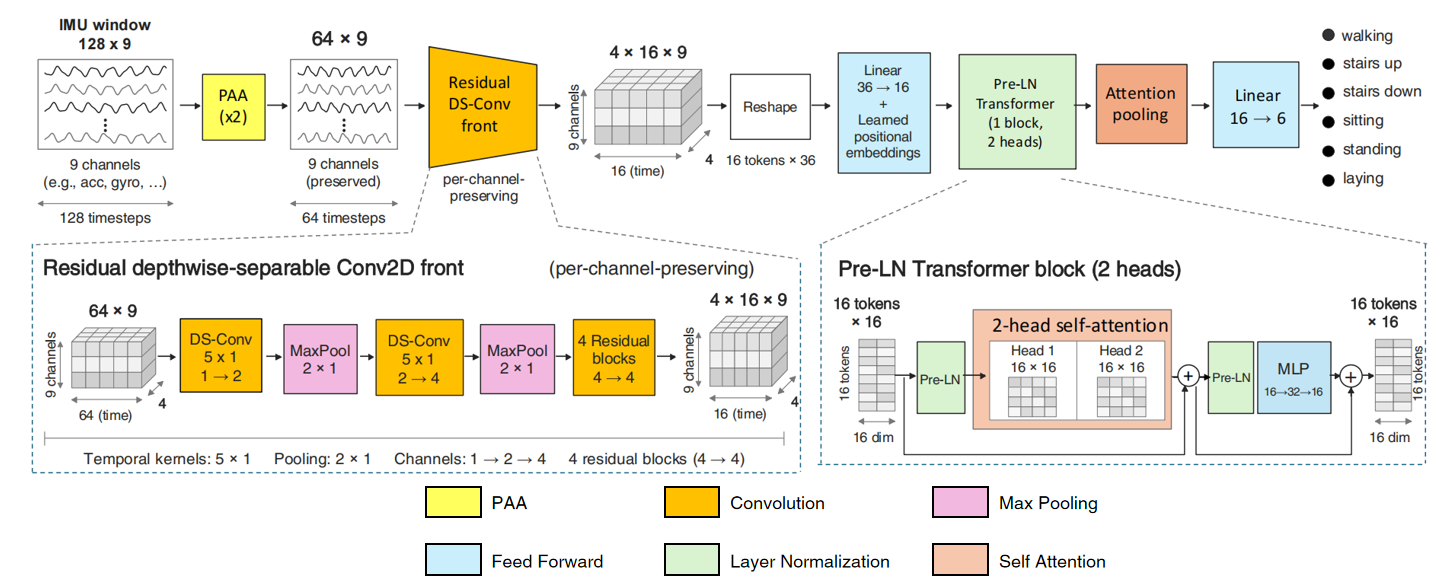}
\caption{Architecture of microHAR Lite-2F for UCI HAR. PAA(2) reduces each input channel from 128 to 64 samples before convolutional feature extraction.}
\label{fig:architecture}
\Description{The UCI HAR Lite-2F pipeline averages each pair of samples, applies two convolutional pooling blocks and four residual convolutional blocks, projects the resulting sequence into 16-dimensional vectors, and uses a single Pre-LN Transformer block, attention pooling, and a six-class output layer.}
\end{figure}

We implemented nine baselines derived from published architectures and explored approximately 30 custom
variants spanning four architectural families: tiny Transformer
backends~\cite{storm2026, lattanzi2024transformers}, the proposed \emph{microHAR} family (a depthwise-separable
convolutional front end with a Transformer aggregator),
MicroBi-derived variants~\cite{microbiconvlstm2026}, and
convolutional-recurrent pipelines~\cite{ordonez2016deepconvlstm}. We evaluate input compression using Piecewise Aggregate Approximation
(PAA)~\cite{keogh2001dimensionality}. We use PAA with an averaging factor of two: each non-overlapping
pair of consecutive samples is replaced by its mean within each sensor channel, reducing a
128-sample window to 64 values per channel while preserving the channel count. Figure~\ref{fig:architecture} presents the
proposed architecture.

We evaluate several variants of microHAR to examine the effects of input compression and model size. The microHAR configuration without PAA processes the original input sequence. The PAA variant averages each non-overlapping pair of samples before convolutional feature extraction. Lite retains this preprocessing and reduces the Transformer's hidden dimension and number of blocks. Wide and Narrow also retain PAA and use a single Transformer block, with a larger hidden dimension in Wide than in Narrow. Within the Lite family, Lite-2F reduces the initial convolutional filter count to two, and Lite-2B reduces the number of residual convolutional blocks to two. Section~\ref{subsec:microHAR-architecture} details these
configurations.

We measure inference energy on a smartphone and a smartwatch using idle-baseline subtraction and two estimates derived from battery telemetry. The resulting comparisons show that reducing parameter count or MAC count does not necessarily yield a proportional reduction in measured energy.

The contributions of this work are twofold.

\quad \textit{(i) Compact HAR configurations that extend the observed energy--weighted F1 frontier}. We introduce microHAR, whose Lite-2F configuration achieves mean weighted F1 of 0.9469 across five seeds on UCI HAR with 3.5K parameters and the lowest measured mean inference energy among the evaluated models on both devices. Relative to our MLP-Mixer baseline~\cite{ojiako2023mlpmixer}, Lite-2F uses approximately $1/120$ as many parameters and $1/95$ as many MACs, with a 1.19-percentage-point reduction in mean weighted F1. Lite-2B provides a second compact operating point, achieving mean weighted F1 of 0.9503 across five seeds with 4.2K parameters.

\quad \textit{(ii) An experimental analysis of recognition--resource trade-offs}. We characterize recognition--resource trade-offs across approximately 30 custom variants and nine baseline implementations derived from published architectures. The experiments examine input compression, temporal aggregation, and convolutional reductions under shared training settings. We target a sub-25K parameter budget for the compact designs and compare them with baselines spanning a wider range of model sizes. Recognition performance is evaluated on UCI HAR~\cite{anguita2013public} and PAMAP2~\cite{PAMAP2}. Our study reports three design observations: (1) PAA reduces measured UCI HAR energy in the evaluated microHAR configuration with a 0.11-percentage-point increase in mean weighted F1; (2) selected Transformer-backed configurations achieve similar mean weighted F1 to the evaluated recurrent models (Section~\ref{subsec:microHAR-derivatives}), with lower measured energy in the PAA-based UCI HAR comparison; and (3) the convolutional reductions quantify the recognition cost of moving below 5K parameters, with five-seed mean weighted F1 ranging from 0.9421 to 0.9519.

\section{Related Work}
\label{sec:related}
We review two threads of prior work directly relevant to our contribution: (i) lightweight neural architectures designed for HAR, which form our baseline set; and (ii) compression and training-time techniques applied to HAR models. We focus on prior work most directly relevant to the evaluated designs; broader HAR surveys provide complementary coverage~\cite{wang2019deep, Bianetal2026}.

\subsection{Light HAR Architectures}
Lightweight HAR architectures use compact convolutional, recurrent, attention, or MLP components. We select nine published architectures spanning these families for a common-protocol comparison, with the adaptations described in Appendix~\ref{app:deviations}. DeepConvLSTM~\cite{ordonez2016deepconvlstm} combines four convolutional layers with two stacked LSTMs and was evaluated on the Opportunity benchmark. Our UCI HAR implementation has 556.4K parameters, exceeding the compact-design budget studied here. TinyHAR~\cite{zhou2022tinyhar} combines a convolutional front end, cross-channel attention, an LSTM, and temporal attention in the published architecture. Our evaluated TinyHAR variant uses a Gated Recurrent Unit (GRU)~\cite{gru} and has 21.4K parameters on UCI HAR; its deviations are documented in Appendix~\ref{app:deviations}.

Transformer backbones have recently reached compact HAR scales, with results that depend on the evaluated architecture and hardware. Lattanzi et al.~\cite{lattanzi2024transformers} evaluated Transformer models on an ESP32 and reported lower recognition accuracy than the convolutional and recurrent alternatives in their tested configurations. STORM~\cite{storm2026} co-designs a hardware-aware tiny Transformer for low-power inertial HAR at a 19.7K-parameter budget. Our Lite-2F configuration uses approximately $1/5.6$ as many parameters (3.5K), and our study additionally measures deployed single-inference energy on consumer devices.

TinierHAR~\cite{tinierhar2025} combines residual depthwise-separable convolutions, a BiGRU, and learned temporal attention pooling. Our UCI HAR configuration has 9.6K parameters. We reproduce it under our uniform protocol and use it as one of our reference baselines. \emph{microHAR} is not a recurrent design: it combines a convolutional front end that preserves the sensor-channel dimension with attention-based temporal aggregation over a compressed input, and extends the observed energy--weighted F1 frontier toward smaller configurations relative to our evaluated recurrent baselines (Section~\ref{sec:result}).

MicroBi-ConvLSTM \cite{microbiconvlstm2026} combines two 1D convolutional blocks with batch normalization and max-pooling, followed by a small bidirectional LSTM and last-timestep aggregation. Our UCI HAR configuration has 10.5K parameters. The author reports macro F1 of 0.9341 on UCI HAR; our reproduction across 5 seeds reports macro F1 0.9290 (weighted F1 0.9262) under subject-disjoint cross-validation with training-fold normalization (Section~\ref{subsec:cv}). This architecture serves as the efficiency baseline against which we measure energy improvements.

MLP-Mixer for HAR \cite{ojiako2023mlpmixer} adapts the MLP-Mixer \cite{tolstikhin2021mlpmixer} architecture to inertial sensor data, alternating token-mixing and channel-mixing MLPs. Our MLP-Mixer configuration uses 421.7K parameters and provides the highest mean weighted F1 in our five-seed UCI HAR evaluation. We use it to quantify the recognition-performance gap associated with compactness, while TinierHAR and MicroBi-ConvLSTM provide comparisons with existing compact architectures.

Table~\ref{tab:bases} summarizes the nine published architectures reproduced in this paper; our proposed \texttt{microHAR} is described in Section~\ref{subsec:microHAR-architecture}.

\begin{table}[h]
\centering
\small
\caption{Baseline implementations derived from published architectures, in chronological order of the source papers. The architecture column describes our implementations; deviations are documented in Appendix~\ref{app:deviations}.}
\label{tab:bases}
\begin{tabularx}{\linewidth}{@{}l l X@{}}
\toprule
Model & Identifier & Architecture \\
\midrule
DeepConvLSTM~\cite{ordonez2016deepconvlstm} & \texttt{deepconvlstm} & 4$\times$ Conv1d $\to$ 2$\times$ LSTM $\to$ FC \\
MobileNet 1D~\cite{howard2017mobilenet} & \texttt{mobilenet} & depthwise-separable Conv1d stack, width multiplier 0.25 \\
TCN~\cite{bai2018tcn} & \texttt{tcn} & dilated causal Conv1d residual blocks \\
TinyHAR (GRU/FC)~\cite{zhou2022tinyhar} & \texttt{tinyhar\_\allowbreak gru} & Conv2d $\to$ channel attention $\to$ GRU $\to$ temporal FC aggregation $\to$ FC \\
MLP-Mixer~\cite{ojiako2023mlpmixer} & \texttt{mlp\_\allowbreak mixer} & alternating token-mixing and channel-mixing MLPs~\cite{tolstikhin2021mlpmixer} \\
MLP-HAR~\cite{zhou2024mlphar} & \texttt{mlp\_\allowbreak har} & parallel time- and frequency-domain (FFT) MLP branches with mixer blocks \\
TinierHAR~\cite{tinierhar2025} & \texttt{tinierhar} & depthwise-separable Conv2d $\to$ BiGRU $\to$ attention pooling $\to$ FC \\
XTinyHAR (standalone)~\cite{lamaakal2025xtinyhar} & \texttt{xtinyhar} & compact Transformer encoder \\
MicroBi-ConvLSTM~\cite{microbiconvlstm2026} & \texttt{microbi\_\allowbreak convlstm} & 2$\times$ Conv1d + max-pool $\to$ BiLSTM $\to$ last timestep $\to$ FC \\
\bottomrule
\end{tabularx}
\end{table}

XTinyHAR \cite{lamaakal2025xtinyhar}, MLP-HAR~\cite{zhou2024mlphar}, MobileNet (1D-adapted)~\cite{howard2017mobilenet}, and TCN~\cite{bai2018tcn} complete our baseline set, spanning Transformer, fully connected, depthwise-separable convolutional, and dilated-convolutional designs, respectively.

The baseline papers use different datasets and evaluation protocols. For example, the TinyHAR and MLP-Mixer HAR studies include Opportunity~\cite{OPPORTUNITY}, PAMAP2~\cite{PAMAP2}, and Daphnet~\cite{daphnet}, while MLP-HAR also includes MotionSense~\cite{motionsense}. MobileNet~\cite{howard2017mobilenet} was developed for mobile vision, and TCN~\cite{bai2018tcn} for general sequence modeling; we adapt these architectures to HAR. The classical Anguita SVM~\cite{anguita2013public} is cited separately as the original UCI HAR benchmark reference. We evaluate all nine neural baselines under a shared protocol: five-fold subject-grouped cross-validation and AdamW~\cite{loshchilov2019adamw} with cosine warm restarts~\cite{loshchilov2017sgdr}. The results compare these implementations under common training settings. TinyHAR (GRU/FC) denotes our variant with a GRU and fully connected temporal aggregation. XTinyHAR (standalone) denotes the student architecture trained without multimodal distillation. These results do not estimate the performance of the original methods under their original training recipes.

\subsection{Model Compression for HAR}
Compression techniques can complement compact architecture design by reducing model size or inference cost during or after training. We consider three widely used approaches to neural network compression: pruning, quantization, and knowledge distillation~\cite[Chapter~14]{rezabook}. We review each in the context of mobile and wearable applications.

Han et al.~\cite{han2015learning} study magnitude-based weight pruning, while He et al.~\cite{he2017channel} prune channels to accelerate convolutional networks. Multi-objective frameworks built on evolutionary algorithms \cite{xu2021genexp} extend the design space further, at an additional computational cost for the search. Our reported deployment comparison uses unpruned FP32 models (Section~\ref{subsec:on-device}).

For mobile quantization, Jacob et al.~\cite{jacob2018quantization} present a training scheme that simulates quantization for integer-arithmetic-only inference. Contoli and Lattanzi~\cite{contoli2023study} evaluate TensorFlow Lite conversion, dynamic quantization, and full-integer quantization for HAR, reporting their effects on recognition performance, latency, and energy. Novac et al.~\cite{Novac2021} study fixed-point quantization and deployment on microcontrollers. The quantization support in our export pipeline is described in Section~\ref{subsec:on-device}.

Soft-label knowledge distillation \cite{hinton2015distilling} has been applied to wearable HAR in several variants, including transformer-based adversarial self-distillation \cite{suh2023tasked} and heterogeneous mutual distillation across architectures \cite{xiao2025heterogeneous}. We include exploratory distillation experiments using MLP-Mixer as teacher for ten student architectures (Appendix~\ref{app:kd}). Under subject-disjoint cross-validation with training-fold normalization, distillation improves three of the ten students, with the largest observed gain for MLP-HAR ($+1.1$ percentage points), the largest student, and reduces weighted F1 for the remaining seven. We therefore treat distillation as a secondary technique at this scale.

Neural architecture search has also been applied to HAR. For instance, HARNAS~\cite{wang2021harnas} applies evolutionary search. We manually design and evaluate approximately 40 architectures to examine specific architectural choices. Our study engages both threads, i.e., the architectural axis through the microHAR family and the nine baseline implementations derived from published architectures, and the training-time axis through the distillation sweep (Appendix~\ref{app:kd}). The export pipeline also supports post-training quantization (Section~\ref{subsec:on-device}).

Under our five-fold subject-grouped UCI HAR evaluation, microHAR Lite-2F achieves mean weighted F1 of 0.9469 with 3.5K parameters. Its parameter count is lower than that of every published baseline architecture evaluated in this study.

\section{Methodology}
\label{sec:method}

This section describes the architecture, dataset processing, training protocol, and deployment measurements. Our evaluation characterizes model performance under shared optimizer and training settings.

\subsection{Datasets}
\label{subsec:dataset}

We use UCI HAR~\cite{anguita2013public} as the primary benchmark for architectural exploration. It contains recordings from 30 subjects performing six activities (walking, walking upstairs, walking downstairs, sitting, standing, and lying). The data were recorded using a waist-mounted IMU sampled at 50~Hz. We use the released 128-sample windows with 50\% overlap (stride 64). Each window has nine channels: total acceleration, body acceleration, and angular velocity, with three axes per signal. We load the released inertial-signal windows, merge the original train and test partitions, and construct new subject-disjoint folds; we do not use the 561-feature representation. Appendix~\ref{app:folds} lists the test subjects and window counts.

PAMAP2~\cite{PAMAP2} records motion from nine subjects wearing IMUs at the wrist, chest, and ankle, sampled at 100~Hz. We use the Protocol recordings and their 12 observed activities; the Optional recordings are excluded. For each IMU, we retain three-axis acceleration from the 16g sensor, gyroscope measurements, and magnetometer measurements, giving 27 input channels. We exclude transient activity labels and rows containing non-finite values in the selected channels. Recordings are split at excluded rows, non-increasing timestamps, and timestamp gaps exceeding 0.015~s, so windows do not span removed data. Window labels use the majority activity within each window, and the observed activity labels are mapped to 12 contiguous output classes. This produces 21{,}337 windows from nine subjects.

We also evaluate the six PAMAP2 activities corresponding to the UCI HAR labels: lying, sitting, standing, walking, and stair ascent/descent. Applying the same processing to this subset produces 12{,}353 windows from eight subjects and uses a six-output classifier. Each model is retrained for this configuration.

Each input window contains 128 samples, and successive windows start 64 samples apart. At the nominal sampling rates, the window durations are 2.56~s for UCI HAR and 1.28~s for PAMAP2, and the update intervals are 1.28 and 0.64~s, respectively. We apply per-channel z-score normalization using the mean and standard deviation over training windows and timesteps within each fold, and apply those statistics unchanged to its test windows. Standard deviations below $10^{-8}$ are replaced by one. No normalization statistics are fitted on test subjects.

\subsection{Cross-Validation Protocol}
\label{subsec:cv}

We use five-fold subject-grouped cross-validation. For UCI HAR, we merge the dataset's official training and test partitions before constructing the folds; we do not use the official train/test split for evaluation. Subjects in a test fold are excluded from its training partition. The deterministic subject-to-fold assignment is shared across models and seeds within each dataset configuration. Seeds control weight initialization and data-loader shuffling. Within each fold, models train for 100 epochs with no early stopping or checkpoint selection; the final model is evaluated once on the test fold. Tables identify results based on five seeds and those based on a single seed. This protocol describes the main recognition comparisons. Earlier PAA results are reported separately in Appendix~\ref{app:paa-variants} because their seed and checkpoint-selection settings were not recorded.

\subsection{Experimental Setup}
\label{subsec:harness}

Table~\ref{tab:harness} summarizes the training settings, inference devices, and runtime. Training settings were selected using TinierHAR~\cite{tinierhar2025} and held fixed for subsequent models, with no per-model or per-dataset tuning. Shared settings support a comparison under one training configuration but may favor some architectures over others; they do not remove selection effects from the architectural exploration. Section~\ref{subsec:on-device} describes the on-device measurement protocol.

\begin{table}[!htbp]
\centering
\small
\caption{Training and inference settings for the main comparison. Earlier exploratory PAA records are described separately in Appendix~\ref{app:paa-variants}.}
\label{tab:harness}
\begin{tabular}{@{}ll@{}}
\toprule
Setting & Value \\
\midrule
Optimizer & AdamW~\cite{loshchilov2019adamw} \\
Learning rate & $1\times10^{-3}$ \\
Weight decay & $1\times10^{-4}$ \\
Schedule & Cosine Annealing with Warm Restarts~\cite{loshchilov2017sgdr}, $T_0 = 10$, $T_{\mathrm{mult}} = 1$ \\
Batch size & 128 \\
Training epochs & 100 (fixed budget; no early stopping or checkpoint selection) \\
Loss & Cross-entropy \\
Training hardware & NVIDIA RTX 5090 Laptop GPU \\
\midrule
Inference hardware (phone) & Samsung Galaxy S9 (Snapdragon 845, Android 10) \\
Inference hardware (watch) & TicWatch S2 (Snapdragon Wear 2100, armv7-a, Wear OS 2) \\
Inference runtime & ONNX Runtime 1.16.3, CPU, single-threaded, FP32 \\
\bottomrule
\end{tabular}
\end{table}

The UCI HAR comparisons informed architecture development as well as final reporting. We did not reserve an independent confirmation cohort or conduct nested architecture selection. The reported results therefore characterize the evaluated configurations under a common training protocol and may reflect selection optimism from repeated inspection of the same folds. Appendix~\ref{app:crcr-family} retains desktop latency and energy for a separate stage-ordering exploration; the deployment comparisons use the target-device measurements.

\FloatBarrier
\subsection{MicroHAR Model Architecture}
\label{subsec:microHAR-architecture}
\label{subsec:models}
The PAA-based microHAR variants combine input averaging, convolutional feature extraction, and Transformer-based temporal aggregation. The convolutional front end follows the residual depthwise-separable structure of TinierHAR~\cite{tinierhar2025}. Residual~\cite{he2016resnet} depthwise-separable~\cite{howard2017mobilenet} convolutional blocks process the sensor channels, the Transformer~\cite{vaswani2017attention} processes the resulting sequence of feature vectors, and attention pooling produces a fixed-length representation for classification. The reference configuration, microHAR without PAA, omits input averaging. The Transformer uses pre-layer normalization (Pre-LN)~\cite{xiong2020layernorm}: layer normalization precedes the self-attention and feed-forward sublayers within each residual block.

For a window with $C$ sensor channels, the convolutional front end treats the input as a tensor of shape $1\times T\times C$, where $T=64$ with PAA(2) and $T=128$ without it. Two residual pooling blocks map the feature-channel count from 1 to $F$ and then $2F$, each halving the temporal dimension. They are followed by $B$ residual blocks without pooling. Each main branch applies a depthwise temporal convolution with kernel $(K,1)$ and padding $(\lfloor K/2\rfloor,0)$, a pointwise convolution, batch normalization, and ReLU. Pooling blocks additionally apply max-pooling with kernel $(2,1)$. A shortcut uses a pointwise convolution and batch normalization when the feature-channel count changes, and matching pooling when required. The two branches are added without a subsequent activation. The reference settings are $F=4$, $B=4$, and $K=5$.

The front produces $T/4$ tokens with $2FC$ features each. A bias-free linear projection maps them to dimension $d$, and a learned positional embedding is added. Each Pre-LN Transformer block uses two attention heads and a feed-forward layer of width $2d$ with GELU; attention and feed-forward dropout probabilities are 0.1. The positional embedding uses truncated-normal initialization with standard deviation 0.02; other layers retain their PyTorch initialization defaults. After a final layer normalization, a learned scalar score $w^\top h_t$ produces temporal weights $a_t=\exp(w^\top h_t)/\sum_j\exp(w^\top h_j)$. The pooled vector $\sum_t a_t h_t$ feeds a linear activity classifier. PAA operates within each channel on the 128-sample windows, which are divisible by two, so no boundary padding is required. In Lite-2F on UCI HAR, $F=2$, $B=4$, $d=16$, and one Transformer block yield 16 tokens with 36 features before projection and a six-class output.

As baselines, we reproduce the nine published models surveyed in Section~\ref{sec:related}. The canonical Anguita SVM \cite{anguita2013public} is the original UCI HAR benchmark reference, but it is not included in our reproduced baseline table because our deployment comparison focuses on neural architectures exported through a common runtime. Model deviations from reference implementations (kernel-size adaptations, missing teacher modalities, dimension fixes) are documented in Appendix \ref{app:deviations}.

We organize custom architectural variants ($\approx$30 models) into four families that examine different architectural choices, including tiny Transformer backends, a depthwise-separable convolutional front end with a Pre-LayerNorm Transformer temporal aggregator, MicroBi-derivatives that augment the convolutional front end, and convolutional--recurrent pipelines.

We also evaluate two orderings of convolutional and recurrent stages: convolution--recurrent--convolution--recurrent (CRCR) and convolution--recurrent--recurrent--convolution (CRRC). Appendix~\ref{app:crcr-family} describes these configurations and reports their results.

We evaluate knowledge distillation using MLP-Mixer as the teacher for ten student architectures. Appendix~\ref{app:kd} reports the training configuration and results.

Table~\ref{tab:modifiers} lists the microHAR configurations introduced in Section~\ref{sec:intro} and their implementation identifiers. In the variant names, B, F, and K denote the residual-block count, initial filter count, and temporal kernel size, respectively. All listed variants except microHAR without PAA apply PAA with an averaging factor of two. Appendix~\ref{app:glossary} explains the identifier suffixes and provides a worked example.

\begin{table}[!htbp]
\centering
\footnotesize
\caption{Readable microHAR variant names and their implementation identifiers. Names in the first column take the prefix microHAR in prose. Changes are relative to the stated parent variant.}
\label{tab:modifiers}
\begin{tabularx}{\linewidth}{@{}l l X@{}}
\toprule
Name & Implementation identifier & Configuration or change \\
\midrule
Without PAA & \texttt{microHAR} & No PAA; Transformer dimension 20, depth 2; four residual blocks, four initial filters, kernel size 5. \\
PAA & \texttt{microHAR\_\allowbreak paa} & Reference configuration with PAA(2) input averaging. \\
Lite & \texttt{microHAR\_\allowbreak paa\_\allowbreak lite} & PAA with Transformer dimension 16, depth 1. \\
Lite-2B & \texttt{microHAR\_\allowbreak paa\_\allowbreak lite\_\allowbreak b2} & Lite with two residual blocks. \\
Lite-2F & \texttt{microHAR\_\allowbreak paa\_\allowbreak lite\_\allowbreak f2} & Lite with two initial filters. \\
Lite-3K & \texttt{microHAR\_\allowbreak paa\_\allowbreak lite\_\allowbreak k3} & Lite with temporal kernel size 3. \\
Lite-2B2F & \texttt{microHAR\_\allowbreak paa\_\allowbreak lite\_\allowbreak b2f2} & Lite with two residual blocks and two initial filters. \\
Lite-3B2F & \texttt{microHAR\_\allowbreak paa\_\allowbreak lite\_\allowbreak b3f2} & Lite with three residual blocks and two initial filters. \\
Min & \texttt{microHAR\_\allowbreak paa\_\allowbreak lite\_\allowbreak min} & Lite-2B2F with temporal kernel size 3. \\
Narrow & \texttt{microHAR\_\allowbreak paa\_\allowbreak fat} & PAA with Transformer dimension 24, depth 1. \\
Wide & \texttt{microHAR\_\allowbreak paa\_\allowbreak wst} & PAA with Transformer dimension 32, depth 1. \\
\bottomrule
\end{tabularx}
\end{table}

\FloatBarrier
\subsection{Performance Metrics}
\label{subsec:metrics}
We evaluate models on weighted F1 and four metrics related to computational efficiency: parameter count, MACs, inference latency, and energy per inference.

\textbf{Recognition performance.} We use weighted F1 as the primary metric. Macro F1 is reported where a direct comparison to a paper using macro F1 is required; the two metrics weight activity classes differently, so comparisons use the same metric on both sides. The tables report mean $\pm$ standard deviation, and each caption states whether the spread is computed across the five folds or across seeds. Absolute differences between F1 scores are expressed in percentage points (pp); for example, a change from 0.94 to 0.95 is an increase of one percentage point.

\textbf{Parameter counts and MACs.} Parameter count describes model size, whereas multiply-accumulate operation (MAC) count describes arithmetic workload per input window. Under a convention that counts multiplication and addition separately, one MAC corresponds to two floating-point operations.

We count MACs using an operator-level counter, including the matrix products within attention. We add analytical counts for fused LSTM kernels, which the counter does not intercept ($4(d_{\mathrm{in}}d_h + d_h^2)$ per timestep, direction, and layer).

\textbf{Inference latency.} We measure the elapsed time of each on-device inference using a high-resolution timer during the benchmark's inference phase (Section~\ref{subsec:on-device}).

\textbf{Energy.} We estimate mean energy per inference by subtracting idle energy consumption from the energy consumed during sustained model execution and dividing by the number of completed inferences. Section~\ref{subsec:on-device} describes the measurement protocol.

\textbf{Statistical reporting.} For models evaluated with five random seeds, we first average weighted F1 across the five subject-disjoint folds for each seed. We then report the mean and standard deviation of these five seed-level averages. Table captions identify results based on a single seed and specify the number of repeated energy-measurement runs for each model and device.

Our comparisons are exploratory and descriptive. We report differences in observed means together with their variability and do not perform hypothesis or equivalence tests. Appendix~\ref{app:seed-uncertainty} adds exploratory intervals over seed-level averages for selected comparisons; these characterize training variability conditional on the fixed data and folds. Small mean differences and overlapping standard deviations should therefore not be interpreted as evidence of statistical equivalence. Variability across seeds was not estimated for single-seed results.

\subsection{On-Device Deployment and Energy Measurement}
\label{subsec:on-device}

We export model instances to FP32 ONNX using PyTorch (operator-set version 14, constant folding enabled). All reported device measurements use FP32 model files. The export utility also supports post-training dynamic INT8 quantization of matrix-multiplication operators; convolution operators are excluded because the targeted runtime lacks the required grouped integer-convolution support. INT8 recognition and on-device energy are outside the reported comparison.

Pruning, weight clustering, and quantization-aware training are outside the reported deployment comparison. We make no empirical claim about their effect on these models.

Prior work examines energy and recognition trade-offs in quantized and adaptive HAR networks on microcontrollers~\cite{daghero2022adaptive}, TensorFlow Lite compression on an ESP32~\cite{contoli2023study}, and early-exit networks for HAR~\cite{Lattanzi2024}. Contoli et al.~\cite{Contoli2024Energy} review energy-aware wearable HAR more broadly. Our measurements target consumer devices and derive two energy estimates from Android\textquotesingle s battery-telemetry interface~\cite{android_batterymanager}.

We estimate deployment energy from battery telemetry collected by native Android and Wear OS applications. These estimates have not been validated against an external power analyzer.

\textbf{Phone.} We evaluate the Android application on a Samsung Galaxy S9 (Snapdragon 845, Android 10). UCI HAR measurements cover six microHAR variants and eight reproduced baselines; MLP-HAR is excluded because its FFT-based preprocessing could not be exported using our workflow. A separate measurement campaign used nine 27-input, 18-output artifacts (Appendix~\ref{app:legacy-energy}). These artifacts differ from the 12- and 6-output models used for the current PAMAP2 recognition results and are not paired with those scores in a Pareto analysis.

\textbf{Watch.} We evaluate the Wear OS app on a TicWatch S2 smartwatch (Snapdragon Wear 2100, armv7-a, Wear OS 2) with eight models in each measurement campaign. MLP-Mixer repeatedly caused the tested smartwatch to reboot during model loading and was therefore excluded from watch measurements.

Both applications share a common measurement core; Appendix~\ref{app:on-device-details} describes the implementation and logging schema. MLP-HAR was excluded from deployment measurements because its FFT-based preprocessing could not be exported using our workflow. Five additional baselines were measured on the phone only. Each inference processes one window of 128 samples, with nine input channels for the UCI HAR artifacts or 27 for the additional artifacts. Each benchmark run proceeds in two phases as follows.

\textit{Phase~A — Idle baseline} (300~s). We run the application in the foreground, keep the screen on at fixed brightness, enable airplane mode, and run no inference loop. We read the battery charge counter at the start and end of the phase and use the change to estimate the idle charge-drain rate $r_{\mathrm{idle}}$.

\textit{Phase~B — Inference loop} (300~s). We use the same setup, but repeatedly execute the loaded model on one fixed synthetic input generated with seed 42 and shaped to match its configuration, using a single runtime thread. We record the drain rate $r_{\mathrm{infer}}$ and per-inference latency from a high-resolution monotonic timer.

We estimate mean energy per inference using Android battery telemetry~\cite{android_batterymanager}. Energy estimation from sampled battery voltage and current has been studied on Android smartphones~\cite{nguyen2016energy}. We report energy above an idle baseline, consistent with the idle-subtracted inference energy metric used by Schauer et al.~\cite{schauer2025performance}.

Our implementation uses two estimators: (i) a \emph{charge-counter delta} estimate and (ii) a \emph{current-monitor integration} estimate. For method~(i), we approximate the additional energy as the baseline-subtracted charge consumption multiplied by a representative battery voltage, then divide by the inference count. Here, $r_{\mathrm{idle}}$ and $r_{\mathrm{infer}}$ are charge-drain rates in $\mu$Ah/s, $\Delta t$ is the inference-phase duration in seconds, $V$ is the average of the idle- and inference-phase mean battery voltages in volts, and $N$ is the inference count:
\begin{equation}
E_{\mathrm{infer}}^{(\mathrm{counter})} = \frac{(r_{\mathrm{infer}} - r_{\mathrm{idle}}) \cdot \Delta t \cdot V \cdot \kappa}{N} \quad [\mu\mathrm{J}].
\label{eq:energy-counter}
\end{equation}
Here $\kappa = 3.6\times10^{3}~\mu\mathrm{J}/(\mu\mathrm{Ah}\cdot\mathrm{V})$ is the unit-conversion constant: since $1~\mathrm{Ah}\cdot 1~\mathrm{V} = 1~\mathrm{Wh} = 3600~\mathrm{J}$, one $\mu$Ah$\cdot$V equals $3600~\mu$J. Method~(ii) samples the same interface's instantaneous current monitor, subtracts the idle-phase mean current from the inference-phase mean, and multiplies by $V\Delta t/N$ with the appropriate unit conversion. The phone's charge counter has approximately 1~mAh resolution, limiting precision over a five-minute phase. On the watch, the charge counter reports no detectable change during either phase and therefore cannot resolve inference energy. We use the current-monitor integration as the primary measurement in Section~\ref{sec:result}, with the charge-counter delta retained as a consistency check on the phone. Both estimates use the same battery-telemetry interface, so their agreement does not establish absolute measurement accuracy.

Implementation details, including the exact Android API identifiers, the unit-normalization fix required for the phone (whose firmware reports current in milliamperes rather than microamperes, contrary to the specification), and other measurement caveats are documented in Appendix~\ref{app:on-device-details}.

To keep measurement conditions consistent, both devices are kept in airplane mode at fixed display brightness throughout, with a screen-on flag preventing doze-mode interference. Models are measured with $\geq$5~minutes of thermal cool-down between runs. CPU frequency control was left at the device's default setting, and the inference process was allowed to run on any available CPU core. The standard deviation of run-level mean latency is below 4\% of the mean for each evaluated model and device. Weighted F1 is computed in the desktop PyTorch pipeline; the reported device timings and energy estimates apply to FP32 ONNX exports. Trained-checkpoint provenance and held-out prediction agreement have not been established for the model files used in the reported device measurements. The energy--weighted F1 comparisons therefore pair desktop recognition scores with execution-cost measurements for the corresponding architectures; they do not establish recognition performance of the measured device artifacts.

\section{Results}
\label{sec:result}

We evaluate the recognition performance retained by compact microHAR configurations and the resource reductions they achieve. We first compare selected configurations across UCI HAR and PAMAP2 (Section~\ref{subsec:pamap2}), then examine the broader UCI HAR baseline set and architectural reductions (Sections~\ref{subsec:baselines}--\ref{subsec:sub5k}). Device measurements establish the observed energy trade-offs, and the Pareto analysis brings recognition performance and deployment cost together (Sections~\ref{subsec:on-device-results}--\ref{subsec:pareto}).

Appendices~\ref{app:kd}--\ref{app:negative} report the distillation experiments, additional PAA variants, recurrent-stage orderings, and other architectural modifications. Appendix~\ref{app:legacy-energy} retains the separately measured 27-input artifacts.

\subsection{Recognition Performance Across Datasets}
\label{subsec:pamap2}

Table~\ref{tab:pamap2} compares six selected microHAR variants with three reference models across UCI HAR and both PAMAP2 activity sets. Each architecture is retrained for each dataset configuration; these experiments evaluate recognition performance across benchmarks rather than cross-dataset transfer of trained models.

\begin{table}[htbp]
\centering
\small
\setlength{\tabcolsep}{3pt}
\caption{Recognition performance across datasets. Weighted F1 is mean $\pm$ standard deviation across five seed-level averages, each based on five subject-disjoint folds. PAMAP2 uses the 12-activity Protocol recordings (9 subjects) or the six-activity subset (8 subjects). Parameter counts are in thousands and refer to the corresponding input and output configuration. Bold marks the highest observed mean in each weighted F1 column.}
\label{tab:pamap2}
\begin{tabular}{@{}lrrrccc@{}}
\toprule
& \multicolumn{3}{c}{Parameters (K)} & \multicolumn{3}{c}{Weighted F1} \\
\cmidrule(lr){2-4}\cmidrule(lr){5-7}
Model & UCI & P12 & P6 & UCI HAR & PAMAP2 (12) & PAMAP2 (6) \\
\midrule
microHAR without PAA & 9.8 & 12.8 & 12.7 & 0.9563 $\pm$ 0.0045 & 0.8153 $\pm$ 0.0154 & \textbf{0.8111 $\pm$ 0.0097} \\
microHAR PAA & 9.5 & 12.5 & 12.4 & 0.9575 $\pm$ 0.0035 & \textbf{0.8252 $\pm$ 0.0070} & 0.8064 $\pm$ 0.0068 \\
microHAR Lite & 4.5 & 6.9 & 6.8 & 0.9519 $\pm$ 0.0014 & 0.8175 $\pm$ 0.0101 & 0.7980 $\pm$ 0.0231 \\
microHAR Lite-2B & 4.2 & 6.6 & 6.5 & 0.9503 $\pm$ 0.0032 & 0.8063 $\pm$ 0.0140 & 0.8097 $\pm$ 0.0096 \\
microHAR Lite-2F & 3.5 & 4.7 & 4.6 & 0.9469 $\pm$ 0.0039 & 0.8119 $\pm$ 0.0123 & 0.7935 $\pm$ 0.0112 \\
microHAR Wide & 12.4 & 17.2 & 17.0 & 0.9558 $\pm$ 0.0038 & 0.8160 $\pm$ 0.0085 & 0.8015 $\pm$ 0.0145 \\
\midrule
TinierHAR & 9.6 & 23.6 & 23.4 & 0.9571 $\pm$ 0.0020 & 0.8222 $\pm$ 0.0203 & 0.8106 $\pm$ 0.0245 \\
MicroBi-ConvLSTM & 10.5 & 12.2 & 11.9 & 0.9262 $\pm$ 0.0061 & 0.7545 $\pm$ 0.0131 & 0.8041 $\pm$ 0.0211 \\
MLP-Mixer & 421.7 & 440.9 & 440.2 & \textbf{0.9588 $\pm$ 0.0014} & 0.7689 $\pm$ 0.0117 & 0.7929 $\pm$ 0.0263 \\
\bottomrule
\end{tabular}
\end{table}

On the 12-activity PAMAP2 task, microHAR PAA has the highest mean weighted F1 (0.8252), followed by TinierHAR (0.8222). All six microHAR variants have higher observed means than MLP-Mixer (0.7689) and MicroBi-ConvLSTM (0.7545). On the six-activity task, microHAR without PAA has the highest mean (0.8111), followed by TinierHAR (0.8106) and Lite-2B (0.8097). These rankings describe observed means under the statistical reporting framework in Section~\ref{subsec:metrics}.

The effect of PAA varies with the activity set. Relative to microHAR without PAA, PAA increases mean weighted F1 by 0.99 percentage points on the 12-activity task but decreases it by 0.47 percentage points on the six-activity task. Lite-2F exceeds Lite-2B by 0.56 percentage points on the 12-activity task, while Lite-2B leads by 1.63 percentage points on the six-activity task. The ranking therefore does not remain fixed across configurations.

Mean weighted F1 is higher on the six-activity PAMAP2 task than on the 12-activity task for three models and lower for six. Changes range from $-$1.95 percentage points for Lite to $+$4.97 percentage points for MicroBi-ConvLSTM. All models retain lower means than in their corresponding UCI HAR evaluations. This comparison does not isolate the cause of the cross-dataset differences: the subject cohort, sensor placements, recording conditions, and selected activities also differ.

\subsection{Comparison with Existing Models}
\label{subsec:baselines}

Table~\ref{tab:baselines} compares nine baseline implementations and three selected microHAR configurations on UCI HAR under the shared training protocol (Section~\ref{sec:method}).

\begin{table}[!htbp]
\centering
\small
\caption{UCI HAR comparison of nine published baselines and three selected microHAR configurations. Baselines are ordered by weighted F1. For each seed, we average weighted F1 over five subject-disjoint folds. We report the mean $\pm$ standard deviation of these averages across five seeds. Phone energy is the battery-telemetry mean $\pm$ standard deviation across 5--9 runs; Appendix~\ref{app:on-device-details} gives per-model counts. Bold marks the highest mean weighted F1 and lowest energy mean in the table.}
\label{tab:baselines}
\begin{tabular}{@{}llrrcc@{}}
\toprule
Model & Family & \#Params & MACs & Weighted F1 & \shortstack[c]{Phone\\$\mu$J/infer} \\
\midrule
MLP-Mixer~\cite{ojiako2023mlpmixer} & MLP-Mixer & 421.7K & 8.0M & \textbf{0.9588 $\pm$ 0.0014} & 4{,}479 $\pm$ 238 \\
TinierHAR~\cite{tinierhar2025} & DSConv+BiGRU+Attn & 9.6K & 455K & 0.9571 $\pm$ 0.0020 & 709 $\pm$ 46 \\
XTinyHAR (standalone)~\cite{lamaakal2025xtinyhar} & Transformer & 285.8K & 2.5M & 0.9502 $\pm$ 0.0024 & 1{,}343 $\pm$ 32 \\
TCN~\cite{bai2018tcn} & Dilated Conv & 206.8K & 31.3M & 0.9397 $\pm$ 0.0027 & 8{,}981 $\pm$ 203 \\
MLP-HAR~\cite{zhou2024mlphar} & MLP & 45.4K & 389K & 0.9317 $\pm$ 0.0054 & --- \\
DeepConvLSTM~\cite{ordonez2016deepconvlstm} & Conv+LSTM & 556.4K & 120M & 0.9272 $\pm$ 0.0030 & 39{,}777 $\pm$ 1{,}249 \\
MicroBi-ConvLSTM~\cite{microbiconvlstm2026} & Conv+BiLSTM & 10.5K & 420K & 0.9262 $\pm$ 0.0061 & 490 $\pm$ 34 \\
MobileNet 1D~\cite{howard2017mobilenet} & DSConv & 207.2K & 1.3M & 0.9107 $\pm$ 0.0083 & 1{,}095 $\pm$ 24 \\
TinyHAR (GRU/FC)~\cite{zhou2022tinyhar} & Conv+GRU+FC & 21.4K & 3.3M & 0.9030 $\pm$ 0.0029 & 3{,}595 $\pm$ 274 \\
\midrule
microHAR PAA & DSConv+Transformer & 9.5K & 238K & 0.9575 $\pm$ 0.0035 & 644 $\pm$ 41 \\
microHAR Lite-2B & DSConv+Transformer & 4.2K & 121K & 0.9503 $\pm$ 0.0032 & 521 $\pm$ 23 \\
microHAR Lite-2F & DSConv+Transformer & 3.5K & 84K & 0.9469 $\pm$ 0.0039 & \textbf{456 $\pm$ 29} \\
\bottomrule
\end{tabular}
\end{table}

Phone-energy measurements are available for eight deployable published baselines and three selected microHAR configurations. MLP-HAR's FFT-based preprocessing could not be exported using our workflow (Section~\ref{subsec:on-device}). MAC counts are per single-window inference. MLP-Mixer achieves the highest mean weighted F1, 0.9588, and serves as the recognition-performance reference. TinierHAR achieves weighted F1 of 0.9571 with 9.6K parameters; MicroBi-ConvLSTM records the lowest mean phone energy among the published baselines. Latency and smartwatch measurements for the deployed models are reported in Section~\ref{subsec:on-device-results}.

For context, Mandal\textquotesingle s UCI HAR comparison reports macro F1 of 0.9637 for its TinierHAR baseline and 0.9341 for MicroBi-ConvLSTM~\cite[Table~III]{microbiconvlstm2026}. Our corresponding across-seed macro F1 means are 0.9585 and 0.9290, within one percentage point of those values. The TinierHAR reference value is from Mandal\textquotesingle s reproduction, not the original TinierHAR evaluation. The evaluation protocols and tuning procedures differ, so these comparisons do not isolate the cause of the gaps. Our TinyHAR GRU/FC variant has the lowest mean weighted F1 among the reproduced baselines, at 0.9030 $\pm$ 0.0029 across five seeds. The original TinyHAR paper does not evaluate UCI HAR~\cite{zhou2022tinyhar}; our configuration and implementation changes are documented in Appendix~\ref{app:deviations}. All values in Table~\ref{tab:baselines} come from our experiments under the shared protocol.

\FloatBarrier
\subsection{Architectural Comparisons and Ablations}
\label{subsec:microHAR-derivatives}

We examine how input compression and reductions to the Transformer and convolutional components change weighted F1 and resource requirements on UCI HAR. Comparisons with alternative temporal backends place these reductions in context. Together, these experiments characterize the trade-offs underlying the compact microHAR configurations defined in Section~\ref{subsec:microHAR-architecture}.

\subsubsection{Temporal Backends}
\label{subsec:hybrid}

We compare five temporal backends using the same 1D convolutional front end: two blocks of convolution, batch normalization, ReLU, and max-pooling, containing approximately 2K parameters. The complete models contain 18.7K--21.0K parameters (Table~\ref{tab:hybrid}).

\begin{table}[h]
\centering
\small
\caption{Hybrid architecture study at $\sim$20K parameters on UCI HAR. All variants share the same 1D convolutional front end; only the temporal backend differs. Weighted F1 is the mean $\pm$ standard deviation (sd) across five folds using seed 42. These variants were not deployed on-device; measured energy for the deployed model set is reported in Section~\ref{subsec:on-device-results}.}
\label{tab:hybrid}
\begin{tabular}{@{}lrr@{}}
\toprule
Temporal backend & Params & Weighted F1 (mean $\pm$ sd) \\
\midrule
Flatten + MLP & 18.7K & 0.9361 $\pm$ 0.0147 \\
BiGRU & 19.7K & 0.9303 $\pm$ 0.0273 \\
BiLSTM (last timestep) & 19.6K & 0.9198 $\pm$ 0.0256 \\
BiLSTM + scalar attention pooling & 19.7K & 0.9301 $\pm$ 0.0215 \\
Transformer ($d=32$, depth=2, mean pooling) & 21.0K & \textbf{0.9375 $\pm$ 0.0258} \\
\bottomrule
\end{tabular}
\end{table}

At $\sim$20K parameters, the Transformer backend records the highest mean weighted F1 (0.9375). The flatten-MLP head records 0.9361, a difference of 0.14 percentage points, and the recurrent backends trail by 0.7 to 1.8 percentage points. Table~\ref{tab:hybrid} reports the fold-level variability for each backend. These differences are descriptive and apply to the evaluated backends with the shared convolutional front end. Section~\ref{subsec:on-device-results} reports energy measurements for selected complete models; those measurements do not isolate the energy cost of the backend alone. All five alternatives achieve higher mean weighted F1 than our TinyHAR GRU/FC variant under the shared training protocol (Table~\ref{tab:baselines}). This comparison does not isolate the contributions of TinyHAR's individual components.

\subsubsection{Complete microHAR Configurations}

The microHAR configurations in Table~\ref{tab:microHAR-derivatives} use the convolutional front end and Pre-LN Transformer described in Section~\ref{subsec:microHAR-architecture}. With PAA, the default front end reduces the sequence to 16 feature vectors before temporal aggregation. We next examine PAA, Transformer width and depth, and convolutional components separately.

\begin{table}[h]
\centering
\small
\caption{MicroHAR architecture variants on UCI HAR. TinierHAR is shown as a reference baseline. Weighted F1 is the mean $\pm$ standard deviation across five seed-level averages, each based on five folds (see Appendix~\ref{app:per-fold}).}
\label{tab:microHAR-derivatives}
\begin{tabularx}{\linewidth}{@{}lrr X@{}}
\toprule
Variant & Params & \shortstack{Weighted F1\\(mean $\pm$ sd)} & Notes \\
\midrule
TinierHAR (baseline)~\cite{tinierhar2025} & 9.6K & 0.9571 $\pm$ 0.0020 & BiGRU + attention pooling \\
\texttt{microHAR} & 9.8K & 0.9563 $\pm$ 0.0045 & \makecell[l]{2D DS-Conv front + Transformer \\($d=20$, depth=2)} \\
\texttt{microHAR\_\allowbreak paa} & 9.5K & \textbf{0.9575 $\pm$ 0.0035} & + PAA(2) input preprocessing \\
\texttt{microHAR\_\allowbreak paa\_\allowbreak wst} & 12.4K & 0.9558 $\pm$ 0.0038 & + \makecell[l]{wide-shallow Transformer \\($d=32$, depth=1)} \\
\bottomrule
\end{tabularx}
\end{table}

The evaluated microHAR configurations have mean weighted F1 values of 0.9558--0.9575, compared with 0.9571 for TinierHAR. The configuration without PAA has higher estimated mean phone energy per inference than TinierHAR (850 versus 709~$\mu$J; Section~\ref{subsec:on-device-results}). With PAA, mean phone energy falls to 644~$\mu$J. The highest mean weighted F1 in this group is 0.9575 for microHAR PAA. It uses approximately $1/44$ as many parameters as MLP-Mixer, with mean weighted F1 lower by 0.13 percentage points (0.9575 versus 0.9588).

Appendix~\ref{app:paa-variants} reports earlier PAA comparisons separately because their seed and checkpoint-selection settings are undocumented.

\subsubsection{PAA Preprocessing}
\label{subsec:paa}
Piecewise Aggregate Approximation (PAA)~\cite{keogh2001dimensionality} is a time-series compression technique that replaces consecutive, non-overlapping segments within each input channel with their means. We evaluate its effect on energy and weighted F1 when paired with attention-based backends (Table~\ref{tab:paa}).

\begin{table}[h]
\centering
\small
\caption{Effect of PAA preprocessing on microHAR, UCI HAR. Weighted F1 is the mean $\pm$ standard deviation across five seed-level averages, each based on five folds. Energy is the measured on-device phone value (current-monitor method, Section~\ref{subsec:on-device-results}).}
\label{tab:paa}
\begin{tabular}{@{}lccc@{}}
\toprule
Variant & Weighted F1 & Phone energy ($\mu$J) & vs. no PAA \\
\midrule
\texttt{microHAR} (no PAA) & 0.9563 $\pm$ 0.0045 & 850 $\pm$ 30 & — \\
\texttt{microHAR\_\allowbreak paa} (PAA factor 2) & 0.9575 $\pm$ 0.0035 & 644 $\pm$ 41 & $+$0.11 pp weighted F1, $-$24\% energy \\
\bottomrule
\end{tabular}
\end{table}

PAA halves the sequence length entering the convolutional front end and, with the same pooling configuration, halves the sequence length entering the Transformer's self-attention.

For the evaluated microHAR configuration on UCI HAR, PAA reduces mean phone energy from 850 to 644~$\mu$J, approximately 24\%, while mean weighted F1 changes from 0.9563 to 0.9575. Halving the sequence length reduces the quadratic attention term by a factor of four, although the reduction in total inference cost also depends on the remaining operations and runtime overhead. The single-seed MicroBi comparison records weighted F1 of 0.9234 with PAA and 0.9255 without it, a decrease of 0.21 percentage points. These results do not establish that PAA benefits every architecture.

Earlier experiments replaced fixed averaging with learned or multi-scale preprocessing. Appendix~\ref{app:paa-variants} reports the recorded fold averages and identifies the reference configuration for each comparison.

\subsubsection{Transformer Width and Depth}
We evaluate whether increasing the hidden dimension can compensate for reducing Transformer depth from two blocks to one (Table~\ref{tab:fat-shallow}). Here, depth denotes the block count and dimension denotes the hidden width. microHAR Narrow uses dimension 24, and microHAR Wide uses dimension 32; both have one block.

\begin{table}[h]
\centering
\small
\caption{Wide-shallow Transformer ablation on microHAR PAA, UCI HAR. Energy is the measured on-device phone value (current-monitor method, Section~\ref{subsec:on-device-results}); microHAR Narrow was not deployed on-device. $^{\dagger}$: mean $\pm$ standard deviation across five seed-level averages; each average uses five folds. The remaining result is the five-fold mean from seed 42.}
\label{tab:fat-shallow}
\begin{tabular}{@{}lcc r c r@{}}
\toprule
Variant & Dim & Depth & Params & Weighted F1 & Energy ($\mu$J) \\
\midrule
\texttt{microHAR\_\allowbreak paa} (baseline) & 20 & 2 & 9.5K & 0.9575 $\pm$ 0.0035$^{\dagger}$ & 644 $\pm$ 41 \\
\texttt{microHAR\_\allowbreak paa\_\allowbreak fat} & 24 & 1 & 7.9K & 0.9499 & — \\
\texttt{microHAR\_\allowbreak paa\_\allowbreak wst} & 32 & 1 & 12.4K & 0.9558 $\pm$ 0.0038$^{\dagger}$ & \textbf{563 $\pm$ 48} \\
\bottomrule
\end{tabular}
\end{table}

Relative to the two-layer baseline, microHAR Wide at $d=32$ reduces measured mean phone energy by 13\% (644 to 563~$\mu$J), with mean weighted F1 of 0.9558 versus 0.9575. microHAR Narrow ($d=24$, one Transformer block) achieves weighted F1 of 0.9499 in its single-seed evaluation and was not deployed on-device. This result does not establish a minimum hidden dimension required to retain recognition performance.

\subsubsection{Convolutional Components}
\label{subsec:sub5k}
We use 0.95 as an illustrative reference for mean weighted F1, not a validated deployment requirement. Starting from microHAR Lite (4.5K parameters, Transformer dimension 16 and depth 1), we evaluate reductions in residual-block count, initial filter count, and temporal kernel size, together with selected combinations of these changes (Table~\ref{tab:sub5k}). The Lite-2B, Lite-2F, and Lite-3K variants reduce the residual-block count, initial filter count, and temporal kernel size, respectively (Table~\ref{tab:modifiers}). All configurations in Table~\ref{tab:sub5k} are evaluated using the same five seeds and five subject-disjoint folds per seed.

\begin{table}[h]
\centering
\small
\caption{Sub-5K parameter ablation on UCI HAR. Weighted F1 is reported as the mean $\pm$ standard deviation across five seed-level averages, each based on five subject-disjoint folds. Each $\Delta$ compares a variant with Lite using the same five seeds and is calculated before rounding. Lite-2B has the smallest parameter count among configurations with an observed five-seed mean above the illustrative 0.95 reference; Lite-2F has the lowest measured mean energy (Section~\ref{subsec:on-device-results}).}
\label{tab:sub5k}
\begin{tabular}{@{}lrrcc@{}}
\toprule
Variant & Params & MACs (K) & Weighted F1 & $\Delta$ vs. Lite (pp) \\
\midrule
\multicolumn{5}{@{}l}{\textit{Five-seed evaluation}} \\
Lite (baseline) & 4.5K & 151 & 0.9519 $\pm$ 0.0014 & --- \\
Lite-3K & 4.4K & 139 ($-$8\%) & 0.9501 $\pm$ 0.0025 & $-$0.19 \\
Lite-2B & 4.2K & 121 ($-$20\%) & \textbf{0.9503 $\pm$ 0.0032} & $-$0.17 \\
\textbf{Lite-2F} & \textbf{3.5K} & \textbf{84 ($-$45\%)} & 0.9469 $\pm$ 0.0039 & $-$0.51 \\
Lite-2B2F & 3.4K & 74 ($-$51\%) & 0.9465 $\pm$ 0.0038 & $-$0.54 \\
Lite-3B2F & 3.4K & 79 ($-$48\%) & 0.9458 $\pm$ 0.0056 & $-$0.61 \\
Min & 3.4K & 69 ($-$54\%) & 0.9421 $\pm$ 0.0030 & $-$0.98 \\
\bottomrule
\end{tabular}
\end{table}

Dropping residual blocks (microHAR Lite-2B, 4.2K parameters, 121K MACs) reduces mean weighted F1 from 0.9519 to 0.9503 while cutting MACs by 20\%; the resulting observed mean remains above the illustrative 0.95 reference. The microHAR Lite-2F variant (3.5K parameters, 84K MACs) reduces the initial filter count from four to two. It delivers the largest MAC reduction among the individually evaluated changes (45\%) with a reduction of 0.51 percentage points in weighted F1, crossing below 0.95, and yields the lowest measured mean on-device energy for UCI HAR. This variant may suit energy-constrained deployments if a 0.51-percentage-point reduction in weighted F1 meets the application requirements.

Relative to Lite-2F, Lite-2B2F uses 12\% fewer MACs and has mean weighted F1 of 0.9465 versus 0.9469. Lite-3B2F and Min record lower means of 0.9458 and 0.9421, respectively.

Reducing the temporal kernel size from five to three (microHAR Lite-3K) reduces MACs by 8\% and yields mean weighted F1 of 0.9501 $\pm$ 0.0025, compared with 0.9519 $\pm$ 0.0014 for Lite across the same five seeds. The observed mean reduction is 0.19 percentage points.

microHAR Lite-2B, at 4.2K parameters, is the smallest evaluated configuration with an observed five-seed mean above the illustrative 0.95 reference (0.9503 $\pm$ 0.0032). Its conditional 95\% confidence interval, $[0.9463, 0.9542]$, spans 0.95 (Appendix~\ref{app:seed-uncertainty}); this comparison describes the observed mean rather than reliable threshold attainment. microHAR Lite-2F, at 3.5K parameters and 84K MACs, has mean weighted F1 lower by a further 0.34 percentage points and records the lowest mean on-device energy among the models measured on each device. Both lie on the observed mean frontier; Lite adds a third sub-5K point on the phone frontier.

Section~\ref{subsec:on-device-results} reports the corresponding on-device measurements. Lite-2F offers lower parameter count, MAC count, and measured mean energy, whereas Lite-2B achieves higher mean weighted F1. Application requirements determine which of these measured trade-offs is preferable.

\subsection{On-Device Energy Measurement}
\label{subsec:on-device-results}

Table~\ref{tab:on-device} reports latency and estimated mean energy per inference during sustained execution on the phone and the smartwatch (specific device details in Section~\ref{subsec:on-device}). Energy estimates use current-monitor integration (Section~\ref{subsec:on-device}), and the phone's unit normalization ($\times 1000$ to convert mA to $\mu$A) is applied. The charge-counter-delta method returned zero for every smartwatch run; we therefore report only the current-integration estimate on the smartwatch.

\begin{table}[h]
\centering
\small
\caption{UCI HAR inference latency (Lat., in $\mu$s) and mean energy per inference during sustained execution (in $\mu$J), mean $\pm$ sd across runs (phone: $n=5$--9; smartwatch: $n=4$--6). Appendix~\ref{app:on-device-details} gives per-model counts. The lower block contains five baselines measured on the phone only; dashes indicate not measured. ``Load fail'' identifies MLP-Mixer's watch loading failure. MLP-HAR is excluded because its FFT-based preprocessing could not be exported using our workflow.}
\label{tab:on-device}
\setlength{\tabcolsep}{3.5pt}
\begin{tabular}{@{}lrr rr rr@{}}
\toprule
 & & & \multicolumn{2}{c}{Phone} & \multicolumn{2}{c}{Smartwatch} \\
\cmidrule(lr){4-5}\cmidrule(lr){6-7}
Model & Params & MACs (K) & Lat. ($\mu$s) & Energy ($\mu$J) & Lat. ($\mu$s) & Energy ($\mu$J) \\
\midrule
\texttt{microHAR\_\allowbreak paa\_\allowbreak lite\_\allowbreak f2} & \textbf{3.5K} & \textbf{84}  & \textbf{200 $\pm$ 5} & \textbf{456 $\pm$ 29} & \textbf{3{,}490 $\pm$ 63} & \textbf{606 $\pm$ 304} \\
\texttt{microHAR\_\allowbreak paa\_\allowbreak lite\_\allowbreak b2} & 4.2K & 121 & 202 $\pm$ 1 & 521 $\pm$ 23           & 3{,}498 $\pm$ 15 & 618 $\pm$ 106         \\
\texttt{microHAR\_\allowbreak paa\_\allowbreak lite}     & 4.5K & 151 & 230 $\pm$ 2 & 544 $\pm$ 17           & 4{,}083 $\pm$ 31 & 1{,}099 $\pm$ 349     \\
\texttt{microHAR\_\allowbreak paa}           & 9.5K & 238 & 307 $\pm$ 11 & 644 $\pm$ 41           & 5{,}382 $\pm$ 61 & 1{,}071 $\pm$ 185     \\
\texttt{microHAR\_\allowbreak paa\_\allowbreak wst}    & 12.4K & 277 & 263 $\pm$ 8 & 563 $\pm$ 48           & 4{,}649 $\pm$ 47 & 997 $\pm$ 180         \\
\texttt{microHAR}                & 9.8K & 517 & 440 $\pm$ 13 & 850 $\pm$ 30           & 7{,}851 $\pm$ 66 & 1{,}439 $\pm$ 565     \\
\texttt{tinierhar}                 & 9.6K & 455 & 349 $\pm$ 6 & 709 $\pm$ 46           & 6{,}299 $\pm$ 56 & 1{,}342 $\pm$ 356     \\
\texttt{microbi\_\allowbreak convlstm}         & 10.5K & 420 & 205 $\pm$ 8 & 490 $\pm$ 34           & 3{,}838 $\pm$ 4 & 850 $\pm$ 101         \\
\texttt{mlp\_\allowbreak mixer} (phone only)   & 421.7K & 8{,}013 & 2{,}280 $\pm$ 72 & 4{,}479 $\pm$ 238      & Load fail                  & Load fail                    \\
\midrule
TinyHAR (GRU/FC)               & 21.4K & 3{,}293 & 1{,}876 $\pm$ 12 & 3{,}595 $\pm$ 274      & ---                        & ---                    \\
MobileNet 1D (phone only)          & 207.2K & 1{,}317 & 488 $\pm$ 5 & 1{,}095 $\pm$ 24       & ---                        & ---                    \\
XTinyHAR (standalone)              & 285.8K & 2{,}549 & 598 $\pm$ 2 & 1{,}343 $\pm$ 32       & ---                        & ---                    \\
TCN (phone only)                   & 206.8K & 31{,}293 & 4{,}409 $\pm$ 80 & 8{,}981 $\pm$ 203      & ---                        & ---                    \\
DeepConvLSTM (phone only)          & 556.4K & 119{,}552 & 18{,}780 $\pm$ 447 & 39{,}777 $\pm$ 1{,}249 & ---                        & ---                    \\
\bottomrule
\end{tabular}
\end{table}

\begingroup
\setlength{\textfloatsep}{12pt plus 2pt minus 2pt}
\begin{figure}[!t]
\centering
\includegraphics[width=\textwidth]{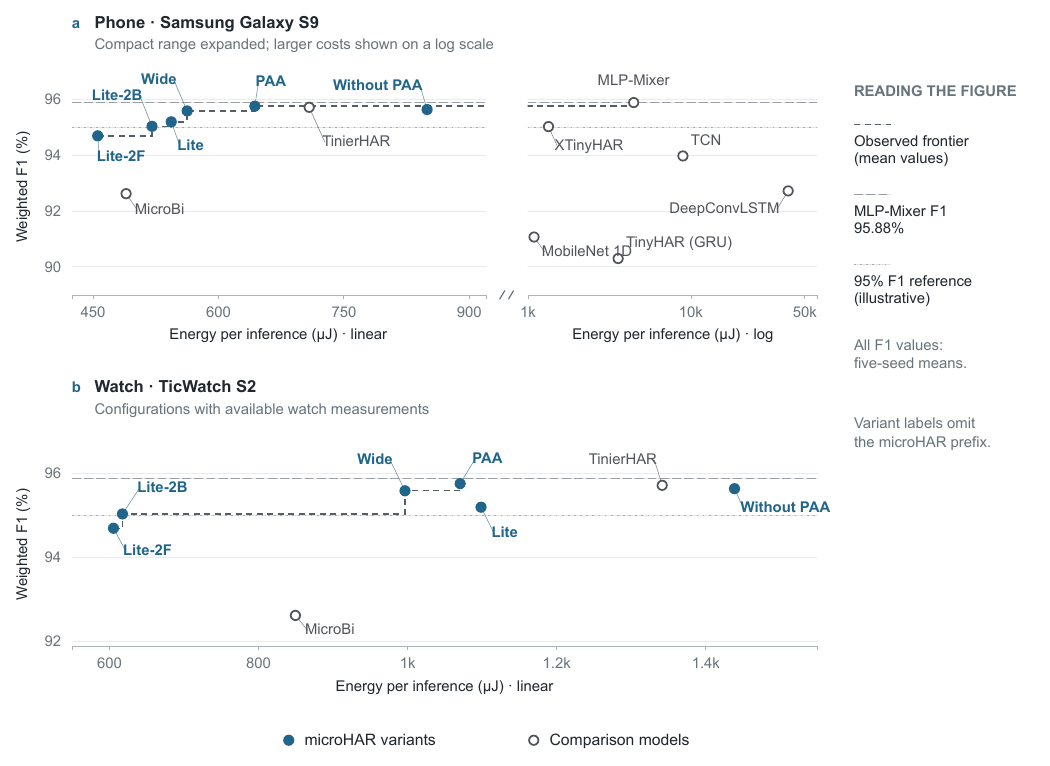}
\caption{Mean energy--weighted F1 trade-offs on UCI HAR for (a) the Samsung Galaxy S9 and (b) the TicWatch S2. The bottom legend identifies microHAR variants with filled blue markers and comparison models with hollow grey markers. Weighted F1 values are means across five seeds, with five subject-disjoint folds per seed. Dashed steps connect configurations non-dominated by observed means among the models measured on each device. The phone energy axis expands the compact range on a linear scale and uses a logarithmic scale after the break; the watch uses a linear energy axis and a different weighted F1 range. Horizontal references show MLP-Mixer's weighted F1 and an illustrative 95\% level. Tables~\ref{tab:pamap2}, \ref{tab:baselines}, and~\ref{tab:on-device} report variability.}
\label{fig:pareto-on-device}
\Description{Two scatter plots compare weighted F1 with mean battery-telemetry energy estimates on a phone and smartwatch. All models use equally sized circles with direct labels; microHAR variants are filled blue, while comparison models have hollow grey markers. Dashed steps trace the observed mean frontier through Lite-2F, Lite-2B, Lite, Wide, PAA, and MLP-Mixer on the phone, and through Lite-2F, Lite-2B, Wide, and PAA on the watch. Lite-2F has the lowest measured mean energy on each device. A bottom legend identifies the two model groups. A right-hand key explains the frontier and horizontal reference lines.}
\end{figure}

As shown in Table~\ref{tab:on-device}, microHAR Lite-2F records the lowest measured mean energy among the evaluated models on both devices for the UCI HAR configuration. Compared with MicroBi-ConvLSTM, the lowest-energy published baseline measured on the phone, Lite-2F uses one-third as many parameters and one-fifth as many MACs, with mean weighted F1 higher by 2.07 percentage points.

\Needspace{4\baselineskip}
Its measured mean phone energy is 456 versus 490~$\mu$J per inference, a modest reduction of 6.9\%. On the smartwatch, the mean energies of Lite-2F (606 $\pm$ 304~$\mu$J) and Lite-2B (618 $\pm$ 106~$\mu$J) differ by 12~$\mu$J, less than either reported standard deviation. Lite-2F also records the lowest mean latency on both devices. Lite-2B sits between Lite-2F and Wide on the phone energy axis at 521 $\pm$ 23 $\mu$J and lies on the observed mean frontier. The comparison between microHAR Lite and Lite-2B illustrates why parameter count and MAC count should be reported separately: the two variants have similar parameter counts (4.5K versus 4.2K), but microHAR Lite performs 25\% more MACs (151K versus 121K) and has higher estimated mean energy per inference (544 versus 521~$\mu$J on the phone; 1{,}099 versus 618~$\mu$J on the smartwatch). Parameter count and MAC count should therefore be considered alongside measured energy (Section~\ref{sec:discussion}).

None of the five additional phone-only baselines enters the measured UCI HAR Pareto frontier. MobileNet~1D has the lowest mean energy among these five (1{,}095 $\pm$ 24~$\mu$J), exceeding every deployed microHAR variant while recording lower weighted F1. Across the same five seeds, standalone XTinyHAR has mean weighted F1 of 0.9502, compared with 0.9503 for Lite-2B. Its measured mean phone energy per inference is approximately $2.6\times$ that of Lite-2B. DeepConvLSTM uses approximately $87\times$ as much phone energy as Lite-2F at lower weighted F1. TCN and DeepConvLSTM use approximately 0.29 and 0.33~$\mu$J per thousand MACs, respectively, further illustrating the variation in energy per operation across architectures.

The UCI HAR latency ordering is the same on both devices for models measured on both. Energy rankings differ for Lite-2B and MicroBi-ConvLSTM, and for Lite, Wide, and PAA. These comparisons should be interpreted alongside the reported run-to-run variation. For the shared models, smartwatch inference takes approximately 17--19 times as long as phone inference.

UCI HAR windows advance every 1.28~s. Applying the measured mean energy $E$ to one inference per update gives an estimated inference power of $E/(1.28~\mathrm{s})$. For the smartwatch (415~mAh at a nominal 3.85~V, approximately 5.8~kJ), the observed means imply 0.47--1.12~mW, or approximately 0.7\%--1.7\% of battery capacity per day. These projections apply energy measured during sustained execution to an assumed deployment schedule; energy under intermittent execution was not measured directly. They exclude sensing and other application costs.

Continuous sensing and OS overhead are excluded from these projections. At one inference every 1.28~s, the measured mean energies imply approximately 0.07\% of the phone's nominal battery capacity (3{,}000~mAh, ${\sim}41.6$~kJ) per day for Lite-2F and approximately 3.5~mW of average inference power for MLP-Mixer. MLP-Mixer failed to load on the tested smartwatch.

Measured phone energy per thousand MACs decreases from approximately 5.4~$\mu$J for Lite-2F to 0.6~$\mu$J for MLP-Mixer. Energy per MAC varies across the evaluated architectures and runtime configurations, so arithmetic workload alone does not explain deployment cost across these models.

Figure~\ref{fig:pareto-on-device} plots the observed mean energy--weighted F1 frontier on both devices. For every model in the figure, we first average weighted F1 over five subject-disjoint folds for each seed, then average the results across five seeds. Energy is the mean across the on-device replicates in Table~\ref{tab:on-device}. The figure shows means only; variability is reported in the tables. The mean-based phone frontier passes through Lite-2F, Lite-2B, Lite, Wide, PAA, and MLP-Mixer; the watch frontier passes through Lite-2F, Lite-2B, Wide, and PAA. These lines describe observed means, not dominance established under measurement uncertainty. The 0.95 line is an illustrative reference. Relative to Lite-2F, MicroBi-ConvLSTM uses five times as many MACs and approximately 7\% more phone energy, while its mean weighted F1 is 2.07 percentage points lower.

\FloatBarrier
\endgroup
\subsection{Measured Trade-offs and Selected Operating Points}
\label{subsec:pareto}

Table~\ref{tab:pareto} summarizes selected operating points from the configurations with five-seed recognition results and device measurements. Figure~\ref{fig:pareto-on-device} shows the measured Pareto frontier for each device.

\begin{table}[!htbp]
\centering
\small
\caption{Selected mean operating points on UCI HAR. Weighted F1 is the mean $\pm$ standard deviation across five seed-level averages, each based on five folds. Phone energy is the current-monitor measurement from Table~\ref{tab:on-device}. Per-device non-dominated frontiers are traced in Figure~\ref{fig:pareto-on-device}.}
\label{tab:pareto}
\begin{tabularx}{\linewidth}{@{}X lrrrr@{}}
\toprule
Selection criterion & Configuration & Params & MACs & Weighted F1 & Phone $\mu$J \\
\midrule
Lowest measured mean energy          & \texttt{microHAR\_\allowbreak paa\_\allowbreak lite\_\allowbreak f2} & \textbf{3.5K} & \textbf{84K} & 0.947 $\pm$ 0.004 & \textbf{456} \\
Smallest with observed mean weighted F1 $\geq$ 0.95    & \texttt{microHAR\_\allowbreak paa\_\allowbreak lite\_\allowbreak b2} & 4.2K          & 121K         & 0.950 $\pm$ 0.003 & 521 \\
Highest mean weighted F1 below 5K              & \texttt{microHAR\_\allowbreak paa\_\allowbreak lite}     & 4.5K          & 151K         & 0.952 $\pm$ 0.001 & 544 \\
Wide single-block Transformer         & \texttt{microHAR\_\allowbreak paa\_\allowbreak wst}      & 12.4K         & 277K         & 0.956 $\pm$ 0.004 & 563 \\
Highest mean weighted F1 below 25K   & \texttt{microHAR\_\allowbreak paa}           & 9.5K          & 238K         & 0.957 $\pm$ 0.004 & 644 \\
Highest mean weighted F1             & \texttt{mlp\_\allowbreak mixer}              & 421.7K        & 8.0M         & \textbf{0.959 $\pm$ 0.001} & 4{,}479 \\
\bottomrule
\end{tabularx}
\end{table}

The preferred configuration depends on the deployment's model-size, workload, energy, and weighted F1 requirements. Table~\ref{tab:pareto} summarizes UCI HAR operating points. Lite-2F has the lowest measured mean energy on both devices, Lite-2B is the smallest evaluated configuration with an observed five-seed mean above the illustrative 0.95 reference, and PAA has mean weighted F1 of 0.9575 compared with 0.9588 for MLP-Mixer while using approximately $1/44$ as many parameters.
MLP-Mixer~\cite{ojiako2023mlpmixer}, with 421.7K parameters, provides the highest mean UCI HAR weighted F1 among the models in the five-seed evaluation. It records mean inference energy of 4{,}479~$\mu$J on the tested phone but fails during loading on the tested smartwatch.

\FloatBarrier
\section{Discussion}
\label{sec:discussion}
This section interprets the results in terms of three questions: how far model size and workload can be reduced for on-device activity recognition, what that reduction costs in recognition performance, and whether compactness and input compression translate into measured energy savings. We treat these separately because model-level metrics (parameters, MACs) and device-level measurements (energy on a phone and a watch) answer different things.

The main contribution of this work is the reduction in model size and computational workload achievable with a measured change in activity recognition performance. On UCI HAR, Lite-2F achieves mean weighted F1 of 0.9469 with 3.5K parameters, compared with 0.9588 and 421.7K parameters for MLP-Mixer. It uses approximately $1/120$ as many parameters, with a 1.19-percentage-point reduction in mean weighted F1. Lite-2B achieves a mean of 0.9503 with 4.2K parameters. These results quantify the recognition cost of moving toward smaller configurations. The effect of PAA depends on the evaluated configuration. On UCI HAR, PAA reduces mean phone energy from 850 to 644~$\mu$J while mean weighted F1 increases by 0.11 percentage points.

The PAMAP2 results show that recognition rankings and the effect of PAA vary across the evaluated dataset configurations. PAA increases mean weighted F1 by 0.99 percentage points relative to the configuration without PAA on the 12-activity task, but decreases it by 0.47 percentage points on the six-activity subset. Thus, the recognition effect of input compression depends on the evaluated configuration. These recognition experiments do not establish device-energy trade-offs for the 12- and six-activity PAMAP2 classifiers.

The resource reductions differ in magnitude across metrics. Relative to MicroBi-ConvLSTM on UCI HAR, Lite-2F uses one-third as many parameters and one-fifth as many MACs, with 2.07 percentage points higher mean weighted F1 and approximately 7\% lower mean phone energy (456 versus 490~$\mu$J). This comparison shows why the compactness claim and the energy claim require separate evidence: parameter and operation counts describe the model, while device measurements characterize its execution cost.

Parameter count and MAC count describe different constraints. Recurrent layers reuse their weights across timesteps, while convolutional layers reuse weights across positions; parameter count alone therefore does not specify workload. In the UCI HAR Lite family, reducing the residual-block count changes parameters from 4.5K to 4.2K and MACs from 151K to 121K, while measured energy changes by different proportions on the phone and watch. The observed trade-offs remain device- and configuration-specific.

\subsection{Limitations}
\label{subsec:threats}

The UCI HAR evaluation folds informed architecture selection, so final UCI HAR scores may be optimistic for the selected variants. PAMAP2 extends the evaluation to a second dataset for selected architectures using the preprocessing described in Section~\ref{subsec:dataset}; this comparison remains exploratory. UCI HAR uses waist-mounted recordings, while PAMAP2 combines wrist, chest, and ankle measurements, so neither comparison establishes recognition performance for wrist-only deployment. Shared training settings may not yield each architecture's best achievable weighted F1.

Energy estimates rely on battery telemetry from one phone and one watch without external instrument validation. Benchmarks repeatedly execute a fixed synthetic input and exclude sensing and input preparation outside the exported model. Trained-weight provenance and prediction agreement remain unverified for the model files used in the reported device measurements. Run-order randomization and standardized state-of-charge limits were not established for this campaign. Sustained-loop estimates do not capture wake-up costs under intermittent execution.

The 12- and 6-output PAMAP2 models have not been measured on either device; the separately reported 18-output artifact energies cannot establish their energy--weighted F1 frontier.

We evaluated nineteen UCI HAR models using five seeds and five subject-disjoint folds per seed. After averaging the fold scores within each seed, the standard deviation across seeds ranges from 0.0014 to 0.0083; MobileNet 1D has the largest value. These estimates describe training variability for the evaluated models under the fixed protocol. Repeated folds share training subjects, and all seeds use the same subject partitions; the 25 fold--seed scores are not treated as independent population replicates. The mean-based frontier and the 0.95 reference do not establish statistical superiority or reliable threshold attainment.

\section{Conclusion and Future Work}
\label{sec:conclusion}

microHAR extends the observed UCI HAR energy--weighted F1 frontier toward compact configurations among the evaluated models. Lite-2F achieves mean weighted F1 of 0.9469 across five seeds with 3.5K parameters and the lowest measured mean inference energy on both test devices. Its parameter count is approximately $1/120$ that of our MLP-Mixer baseline, with a 1.19-percentage-point reduction in mean weighted F1. Lite-2B achieves a higher mean weighted F1 of 0.9503 across five seeds with 4.2K parameters.

These results demonstrate the scope for reducing HAR model size while retaining recognition performance and establish the corresponding measured energy trade-offs on the tested devices. The changing PAMAP2 rankings show that the preferred configuration remains dependent on the evaluated sensing setup and activity set.

We release the training environment, all model implementations, the multi-trial profiler, the ONNX exporter, and both benchmarking applications as open-source artifacts. Future work includes single-wrist and fine-grained-gesture evaluation, quantization-aware training for the small Transformer blocks, and NPU and DSP characterization on newer wearable hardware.

\bibliographystyle{ACM-Reference-Format}
\bibliography{bibliography}

\clearpage
\appendix
\section{Appendix}
\label{app:appendix}

\begingroup
\setlength{\intextsep}{8pt plus 2pt minus 2pt}
\setlength{\textfloatsep}{12pt plus 2pt minus 2pt}
\setlength{\floatsep}{8pt plus 2pt minus 2pt}
\subsection{Subject Folds and Window Counts}
\label{app:folds}
Table~\ref{tab:folds} lists the held-out subjects and windows in each deterministic fold. All remaining subjects form its training partition. The artifact file \texttt{data/fold\_\allowbreak assignments.json} additionally lists per-class test-window counts. Training windows are shuffled within each epoch; test windows are evaluated without shuffling.
\begin{table}[htbp]
\centering
\small
\caption{Test subjects and window counts in the five subject-disjoint folds. PAMAP2 identifiers follow the original recording filenames.}
\label{tab:folds}
\begin{tabular}{@{}lllr@{}}
\toprule
Dataset & Fold & Test subjects & Test windows \\
\midrule
UCI HAR & 1 & 5, 10, 15, 20, 25, 30 & 2{,}070 \\
UCI HAR & 2 & 4, 9, 14, 19, 24, 29 & 2{,}013 \\
UCI HAR & 3 & 3, 8, 13, 18, 23, 28 & 2{,}067 \\
UCI HAR & 4 & 2, 7, 12, 17, 22, 27 & 1{,}995 \\
UCI HAR & 5 & 1, 6, 11, 16, 21, 26 & 2{,}154 \\
PAMAP2 (12) & 1 & 104, 109 & 2{,}728 \\
PAMAP2 (12) & 2 & 103, 108 & 4{,}897 \\
PAMAP2 (12) & 3 & 102, 107 & 5{,}117 \\
PAMAP2 (12) & 4 & 101, 106 & 5{,}734 \\
PAMAP2 (12) & 5 & 105 & 2{,}861 \\
PAMAP2 (6) & 1 & 103, 108 & 3{,}014 \\
PAMAP2 (6) & 2 & 102, 107 & 3{,}035 \\
PAMAP2 (6) & 3 & 101, 106 & 3{,}155 \\
PAMAP2 (6) & 4 & 105 & 1{,}513 \\
PAMAP2 (6) & 5 & 104 & 1{,}636 \\
\bottomrule
\end{tabular}
\end{table}

\subsection{Hyperparameter and Variant Naming Convention}
\label{app:glossary}

Table~\ref{tab:implementation-suffixes} defines the modifier suffixes.

\begin{table}[!htbp]
\centering
\small
\caption{Modifier suffix glossary. Modifier suffixes are appended from left to right.}
\label{tab:implementation-suffixes}
\begin{tabularx}{\linewidth}{@{}l X@{}}
\toprule
Suffix & What it changes \\
\midrule
\texttt{\_\allowbreak paa} & PAA (Piecewise Aggregate Approximation) input preprocessing: averages non-overlapping pairs of consecutive samples within each channel. \\
\texttt{\_\allowbreak paa\_\allowbreak pre} & Applies PAA(2) at the input while retaining the original max-pooling layers in the convolutional stack. \\
\texttt{\_\allowbreak lite} & Smaller Transformer: dim=16, depth=1 (vs. defaults dim=20, depth=2). \\
\texttt{\_\allowbreak fat}, \texttt{\_\allowbreak wst} & Wide-Shallow Transformer variants: a single Transformer block with a wider hidden dimension (\texttt{\_\allowbreak fat}: dim=24; \texttt{\_\allowbreak wst}: dim=32) at depth=1, replacing the default two stacked narrower blocks. WST abbreviates Wide-Shallow Transformer and denotes the variant at dim=32. \\
\texttt{\_\allowbreak b<N>} & \texttt{nb\_\allowbreak conv\_\allowbreak blocks}=N (residual conv blocks beyond the 2 mandatory pooling blocks). \\
\texttt{\_\allowbreak f<N>} & \texttt{nb\_\allowbreak filters}=N (initial conv channel count). \\
\texttt{\_\allowbreak k<N>} & \texttt{kernel\_\allowbreak size}=N (time-axis convolution kernel; default 5). \\
\texttt{\_\allowbreak min} & Shorthand for \texttt{\_\allowbreak b2 \_\allowbreak f2 \_\allowbreak k3} — combines block, filter, and kernel reductions. \\
\bottomrule
\end{tabularx}
\end{table}

The Wide configuration is labeled \texttt{microHAR\_\allowbreak paa\_\allowbreak wst} in the tables; its training-registry identifier is \texttt{microhar\_\allowbreak paa\_\allowbreak fat32}. Both denote the PAA model with Transformer dimension 32 and depth 1.

Model variants follow a \texttt{<base>\_\allowbreak <modifier>[\_\allowbreak <modifier>...]} convention. Published baseline architectures are summarized in Table~\ref{tab:bases} (Section~\ref{sec:related}); \texttt{microHAR} is the configuration without PAA (Section~\ref{subsec:microHAR-architecture}), and \texttt{crcr}/\texttt{crrc} are exploration-only pipeline orderings (Appendix~\ref{app:crcr-family}); readable variant names are mapped to implementation identifiers in Table~\ref{tab:modifiers} (Section~\ref{subsec:microHAR-architecture}).

For example, \texttt{microHAR\_\allowbreak paa\_\allowbreak lite\_\allowbreak f2} denotes microHAR Lite-2F. It averages adjacent input samples, uses one Transformer block with dimension 16, and reduces the initial convolutional filter count from four to two. On UCI HAR, its two pooling blocks and four additional residual blocks produce 16 tokens with 36 features each before the projection to dimension 16. Figure~\ref{fig:architecture} and Section~\ref{subsec:microHAR-architecture} specify the complete computation.

\FloatBarrier
\subsection{Adaptations of Published Baseline Architectures}
\label{app:deviations}

Notable per-model deviations from reference implementations:

\begin{itemize}
\item \textbf{TinyHAR}~\cite{zhou2022tinyhar}: our evaluated variant uses a GRU and fully connected temporal aggregation, whereas the published architecture uses an LSTM and temporal attention. Our implementation sizes the channel-aggregation input to match the convolutional output and has 21.4K parameters on UCI HAR.
\item \textbf{XTinyHAR}~\cite{lamaakal2025xtinyhar}: trained as a standalone student (no knowledge distillation), since UCI HAR has no skeleton modality required by the paper's multimodal distillation recipe.
\item \textbf{MobileNet 1D}~\cite{howard2017mobilenet}: adapted from 2D image classification to 1D temporal classification, with $\alpha=0.25$ width multiplier (the smallest variant specified in the original paper).
\item \textbf{MLP-HAR}~\cite{zhou2024mlphar}: our implementation uses a one-sided real FFT (\texttt{torch.fft.rfft}), which yields $\tau/2 + 1 = 9$ frequency bins for $\tau=16$. We size the frequency embedding accordingly. This is an implementation choice; the original paper describes an FFT representation and lists $f=16$ for $\tau=16$ in Table~1.
\item \textbf{MLP-Mixer for HAR}~\cite{ojiako2023mlpmixer}: our UCI HAR configuration has 421.7K parameters. The reported results characterize this configuration under our evaluation protocol, rather than the dataset-specific configurations evaluated in the original study.
\end{itemize}

\subsection{Per-Fold Weighted F1 of Selected Models}
\label{app:per-fold}

Table~\ref{tab:per-fold} reports per-fold weighted F1 for selected models, averaged across seeds 42, 123, 456, 789, and 2024.

\begin{table}[!htbp]
\centering
\small
\caption{Per-fold weighted F1, averaged across five seeds. The final column reports the mean $\pm$ standard deviation of the five seed-level averages, each based on five folds.}
\label{tab:per-fold}
\begin{tabular}{@{}lcccccc@{}}
\toprule
Model & Fold 1 & Fold 2 & Fold 3 & Fold 4 & Fold 5 & Mean $\pm$ sd \\
\midrule
\texttt{mlp\_\allowbreak mixer} (reference)  & 0.9375 & 0.9491 & 0.9653 & 0.9774 & 0.9644 & 0.9588 $\pm$ 0.0014 \\
\texttt{microHAR\_\allowbreak paa}  & 0.9328 & 0.9627 & 0.9573 & 0.9710 & 0.9635 & 0.9575 $\pm$ 0.0035 \\
\texttt{tinierhar}  & 0.9408 & 0.9504 & 0.9597 & 0.9704 & 0.9639 & 0.9571 $\pm$ 0.0020 \\
\texttt{microHAR}  & 0.9440 & 0.9431 & 0.9578 & 0.9758 & 0.9610 & 0.9563 $\pm$ 0.0045 \\
\texttt{microHAR\_\allowbreak paa\_\allowbreak wst}  & 0.9468 & 0.9433 & 0.9572 & 0.9669 & 0.9649 & 0.9558 $\pm$ 0.0038 \\
\texttt{microHAR\_\allowbreak paa\_\allowbreak lite\_\allowbreak b2} & 0.9376 & 0.9297 & 0.9638 & 0.9673 & 0.9530 & 0.9503 $\pm$ 0.0032 \\
\texttt{microHAR\_\allowbreak paa\_\allowbreak lite\_\allowbreak f2} & 0.9337 & 0.9286 & 0.9565 & 0.9615 & 0.9541 & 0.9469 $\pm$ 0.0039 \\
\bottomrule
\end{tabular}
\end{table}

Each cell is the mean across the five seeds for that model and fold. The rightmost column reports the mean and standard deviation across the five seed-level fold averages. Standard deviations in this set range from 0.0014 to 0.0045; microHAR without PAA has the largest observed value.

\FloatBarrier
\subsection{Exploratory Seed-Level Uncertainty}
\label{app:seed-uncertainty}
For each model, we average its five fold scores within each seed. For each comparison in Table~\ref{tab:seed-differences}, we subtract the matched seed-level averages and form an approximate 95\% Student-$t$ interval as $\bar{\delta}\pm t_{0.975,4}s_\delta/\sqrt{5}$. The five seeds, rather than the 25 fold--seed scores, are the replication units. This exploratory analysis assumes independent seed realizations and approximately normal seed-level differences. The intervals describe training variability conditional on the fixed subject partitions; they do not account for architecture selection, uncertainty over new subjects, or multiple comparisons, and are not used for confirmatory significance claims. Differences are calculated before rounding the displayed model scores.

\begin{table}[htbp]
\centering
\small
\caption{Exploratory paired differences in UCI HAR weighted F1 across five seed-level averages. Differences and interval endpoints are in percentage points.}
\label{tab:seed-differences}
\begin{tabular}{@{}lrr@{}}
\toprule
Comparison & Mean difference & Conditional 95\% interval \\
\midrule
PAA minus without PAA & $+0.11$ & $[-0.84, +1.06]$ \\
Lite-2F minus Lite & $-0.51$ & $[-0.97, -0.05]$ \\
Lite-2B minus Lite-2F & $+0.34$ & $[-0.32, +1.00]$ \\
PAA minus MLP-Mixer & $-0.13$ & $[-0.59, +0.33]$ \\
\bottomrule
\end{tabular}
\end{table}

The analogous conditional interval for Lite-2B's mean weighted F1 is $[0.9463, 0.9542]$. It spans 0.95, so its mean of 0.9503 does not establish reliable attainment of that reference.

\subsection{Knowledge Distillation Experiments}
\label{app:kd}
We evaluate knowledge distillation using seed 42 and the fixed-epoch protocol described in Section~\ref{subsec:cv}. The teacher is retrained for each fold. For each student, $\Delta$ reports the difference between training with and without distillation using matched folds, seed, and training settings.

To test the feasibility of knowledge distillation, we implemented the standard Hinton soft-label formulation~\cite{hinton2015distilling}: loss $= \alpha \cdot \mathrm{CE} + (1-\alpha) \cdot T^{2} \cdot \mathrm{KL}(\mathrm{student}/T, \mathrm{teacher}/T)$ with temperature $T = 3.0$ and task-loss weight $\alpha = 0.5$. We use the 421.7K-parameter MLP-Mixer architecture as the teacher for ten student architectures. Table~\ref{tab:kd} reports all pairings.

\begin{table}[!htbp]
\centering
\small
\caption{Knowledge distillation across ten students with MLP-Mixer as teacher, under the fixed-epoch protocol. Weighted F1 values are five-fold means using seed 42. The $\Delta$ column compares training with and without distillation using matched folds, seed, and training settings; differences are in percentage points.}
\label{tab:kd}
\begin{tabular}{@{}lrcc l@{}}
\toprule
Student & Params & Plain weighted F1 & $+$KD weighted F1 & $\Delta$ (pp) \\
\midrule
\texttt{mlp\_\allowbreak har} & 45.4K & 0.9243 & \textbf{0.9349} & \textbf{$+$1.06} \\
\texttt{microbi\_\allowbreak diff} & 11.9K & 0.9228 & 0.9244 & $+$0.16 \\
\texttt{microbi\_\allowbreak bigru} & 8.4K & 0.9232 & 0.9238 & $+$0.06 \\
\texttt{microbi\_\allowbreak paa} & 10.5K & 0.9234 & 0.9226 & $-$0.08 \\
\texttt{tinierhar} & 9.6K & 0.9567 & 0.9553 & $-$0.14 \\
\texttt{microbi\_\allowbreak convlstm} & 10.5K & 0.9255 & 0.9218 & $-$0.37 \\
\texttt{microbi\_\allowbreak paa\_\allowbreak pre} & 10.5K & 0.9248 & 0.9195 & $-$0.53 \\
\texttt{microHAR\_\allowbreak paa\_\allowbreak wst} & 12.4K & 0.9563 & 0.9507 & $-$0.56 \\
\texttt{crrc} & 21.1K & 0.9446 & 0.9367 & $-$0.79 \\
\texttt{crcr} & 21.1K & 0.9361 & 0.9277 & $-$0.84 \\
\bottomrule
\end{tabular}
\end{table}

Under the evaluated fixed-epoch distillation configuration, weighted F1 increased for three of the ten students and decreased for seven. The largest increase was 1.06 percentage points for MLP-HAR. These results indicate that distillation did not consistently improve weighted F1 under this training configuration.

We additionally tested microHAR as an alternative teacher for three students. It produced higher student weighted F1 than the MLP-Mixer teacher for CRCR (0.9342 versus 0.9277), MicroBi-ConvLSTM (0.9232 versus 0.9218), and MicroBi with pre-convolution PAA (0.9316 versus 0.9195). These comparisons show that teacher choice affected the results, but do not isolate whether model capacity or architectural similarity caused the differences.

\FloatBarrier
\subsection{Earlier PAA Comparisons}
\label{app:paa-variants}

Table~\ref{tab:paa-variants} reports means recomputed from the five recorded UCI HAR fold scores per configuration in the earlier results file. Each difference uses the fixed-PAA reference from that same file. These records do not identify the seed or checkpoint-selection settings, so they are not pooled with the five-seed evaluation or used to support the main five-seed comparisons. The retained scores and calculation are included in the artifact as \texttt{data/paa\_\allowbreak earlier\_\allowbreak folds.csv} and \texttt{audit\_\allowbreak results.py}.

Learned PAA replaces fixed averaging with a depthwise convolution of kernel size and stride two, initialized to averaging. Hierarchical PAA concatenates factor-two and factor-four averages after repeating the coarser sequence to align timesteps. The reference configurations use dimension 20 and two Transformer blocks (PAA), or dimension 32 and one block (Wide). All comparisons below concern these implemented configurations; they do not identify a causal mechanism.

\begin{table}[htbp]
\centering
\small
\caption{Earlier PAA comparisons on UCI HAR. Scores are means of five recorded folds per configuration, not five-seed means. Changes in weighted F1 are in percentage points relative to the listed fixed-PAA reference.}
\label{tab:paa-variants}
\begin{tabular}{@{}llrrr@{}}
\toprule
Modification & Reference & \shortstack{Reference\\weighted F1} & \shortstack{Modified\\weighted F1} & Change (pp) \\
\midrule
Learned PAA & PAA & 0.9592 & 0.9587 & $-$0.05 \\
Learned PAA & Wide & 0.9647 & 0.9582 & $-$0.65 \\
Hierarchical PAA & PAA & 0.9592 & 0.9552 & $-$0.40 \\
Hierarchical PAA & Wide & 0.9647 & 0.9559 & $-$0.88 \\
\bottomrule
\end{tabular}
\end{table}

\Needspace{5\baselineskip}
The recorded hierarchical-PAA differences are $-0.40$ and $-0.88$ percentage points. Learned PAA reduces the recorded mean weighted F1 by 0.05 percentage points for the PAA configuration and 0.65 percentage points for Wide. Assessing whether these differences persist under the main evaluation protocol requires matched reruns with documented seeds and checkpoint selection.

\subsection{Convolutional--Recurrent Pipeline Exploration}
\label{app:crcr-family}

During architectural exploration we tested the effect of stage ordering in pipelines that combine convolutional and recurrent layers at the $\sim$21K parameter scale (Table~\ref{tab:crcr}). The CRCR variant alternates Conv $\to$ LSTM$_{\mathrm{fw}}$ $\to$ Conv $\to$ LSTM$_{\mathrm{bw}}$; the CRRC variant stacks the two directional LSTMs sequentially between convolutional stages.

\begin{table}[h]
\centering
\small
\caption{Effect of stage ordering in convolutional-recurrent pipelines at $\sim$21K parameters. Weighted F1 is the five-fold mean using seed 42. Latency and energy were measured on the desktop GPU. These variants were not measured on the phone or smartwatch.}
\label{tab:crcr}
\begin{tabular}{@{}lrrcc@{}}
\toprule
Variant & Params & Weighted F1 & Lat. (ms) & Energy ($\mu$J) \\
\midrule
CRCR (interleaved) & 21.1K & 0.9361 & 2.27 & 110{,}867 \\
CRRC (stacked directional) & 21.1K & 0.9446 & 2.19 & 115{,}013 \\
\bottomrule
\end{tabular}
\end{table}

CRRC records weighted F1 of 0.9446, compared with 0.9361 for CRCR, a difference of 0.85 percentage points. Both use 21.1K parameters. CRRC has lower desktop latency (2.19 versus 2.27~ms) but higher desktop energy (115{,}013 versus 110{,}867~$\mu$J).

Neither variant was selected for on-device measurement, so its position on a mobile energy--weighted F1 frontier is unknown.

\subsection{Additional Architectural Variants}
\label{app:negative}

Table~\ref{tab:negatives} documents additional configurations from the earlier architectural exploration.

\begin{table}[!htbp]
\centering
\small
\setlength{\tabcolsep}{4pt}
\caption{Additional configurations from earlier UCI HAR experiments. Weighted F1 is the mean of five recorded folds, not a five-seed mean. These records do not establish matched effects relative to reference models.}
\label{tab:negatives}
\begin{tabularx}{\linewidth}{@{}>{\raggedright\arraybackslash}p{0.22\linewidth}rr >{\raggedright\arraybackslash}X@{}}
\toprule
Configuration & Params & \shortstack{Weighted\\F1} & Implemented change \\
\midrule
Differential inputs & 11.9K & 0.9385 & Adds first- and second-order temporal differences to MicroBi inputs. \\
Channel dropout & 10.5K & 0.9389 & Randomly masks input channels during MicroBi training. \\
Hybrid pooling & 10.7K & 0.9367 & Concatenates mean and last-timestep BiLSTM representations. \\
Recurrent projection & 11.3K & 0.9371 & Adds a linear projection and GELU between the CRRC recurrent stages, with reduced downstream width. \\
CRCR residuals & 21.6K & 0.9385 & Adds residual connections to the interleaved pipeline. \\
Depthwise-separable convolutions & 16.5K & 0.9359 & Replaces both CRCR Conv1d layers with depthwise and pointwise convolutions. \\
MicroBi with BiGRU & 8.4K & 0.9318 & Replaces the BiLSTM with a bidirectional GRU at the same hidden dimension. \\
LRU backend~\cite{orvieto2023lru} & 24.7K & 0.9351 & Uses an LRU-based temporal backend after a 1D convolutional front end. \\
Mamba backend~\cite{gu2024mamba} & 36.5K & 0.9477 & Uses a selective state-space backend after a 1D convolutional front end. \\
\bottomrule
\end{tabularx}
\end{table}

Weighted F1 values are means of five recorded UCI HAR folds per configuration. The retained records do not establish the seed, checkpoint-selection settings, or a matched reference run for every modification, so we report the recorded scores without attributing a performance change to the modification. These scores are separate from the five-seed results. The Mamba configuration uses 36.5K parameters and exceeds the sub-25K design budget. The artifact retains the implementation identifiers and source rows in \texttt{data/additional\_\allowbreak variant\_\allowbreak folds.csv}; \texttt{audit\_\allowbreak results.py} recomputes the means.

\FloatBarrier
\subsection{Additional 27-Channel Artifact Measurements}
\label{app:legacy-energy}

Table~\ref{tab:pamap2-energy} reports measurements from model files with 27 input channels, 18 output classes, and 128-sample input sequences. Parameter and MAC counts refer to those measured models. The PAMAP2 recognition results in Table~\ref{tab:pamap2} use separately trained models with 12 or six output classes, whose device energy has not been measured. We therefore do not pair those recognition scores with these energy measurements to construct a PAMAP2 Pareto frontier.

\begin{table}[!htbp]
\centering
\small
\caption{Recorded latency and energy for the original 27-input, 18-output artifacts. These are not measurements of the 12- or 6-output models in Table~\ref{tab:pamap2}. Values are mean $\pm$ sd across runs; $n=5$ except Lite on the phone ($n=10$), Lite on the watch ($n=6$), and MicroBi-ConvLSTM on the watch ($n=4$). Energy uses current integration. ``Load fail'' denotes failure during watch loading.}
\label{tab:pamap2-energy}
\begin{tabular}{@{}lrrrrrr@{}}
\toprule
& & & \multicolumn{2}{c}{Phone} & \multicolumn{2}{c}{Smartwatch} \\
\cmidrule(lr){4-5} \cmidrule(lr){6-7}
Model & Params & MACs & Lat. ($\mu$s) & Energy ($\mu$J) & Lat. ($\mu$s) & Energy ($\mu$J) \\
\midrule
MicroBi-ConvLSTM                 & 12.5K  & 605K   & 239 $\pm$ 6    & 845 $\pm$ 68   & 4{,}787 $\pm$ 43  & 1{,}054 $\pm$ 196 \\
\texttt{microHAR\_\allowbreak paa\_\allowbreak lite\_\allowbreak f2} & 4.8K   & 169K   & 253 $\pm$ 2    & 849 $\pm$ 50   & 4{,}724 $\pm$ 4   & 1{,}333 $\pm$ 233 \\
\texttt{microHAR\_\allowbreak paa\_\allowbreak lite\_\allowbreak b2} & 6.7K   & 282K   & 290 $\pm$ 4    & 922 $\pm$ 47   & 5{,}383 $\pm$ 15  & 1{,}673 $\pm$ 79 \\
\texttt{microHAR\_\allowbreak paa\_\allowbreak lite}     & 7.0K   & 372K   & 350 $\pm$ 10   & 979 $\pm$ 65   & 6{,}455 $\pm$ 21  & 1{,}655 $\pm$ 124 \\
\texttt{microHAR\_\allowbreak paa\_\allowbreak wst}      & 17.4K  & 534K   & 384 $\pm$ 12   & 1{,}059 $\pm$ 133 & 7{,}077 $\pm$ 18 & 1{,}686 $\pm$ 199 \\
\texttt{microHAR\_\allowbreak paa}           & 12.6K  & 467K   & 430 $\pm$ 4    & 1{,}154 $\pm$ 44  & 7{,}803 $\pm$ 34 & 1{,}761 $\pm$ 195 \\
\texttt{microHAR}                & 13.0K  & 975K   & 663 $\pm$ 9    & 1{,}562 $\pm$ 43  & 12{,}479 $\pm$ 27 & 2{,}888 $\pm$ 300 \\
TinierHAR                        & 23.8K  & 1{,}264K & 612 $\pm$ 8  & 1{,}580 $\pm$ 62  & 11{,}883 $\pm$ 70 & 2{,}722 $\pm$ 228 \\
MLP-Mixer (phone only)           & 441.7K & 8{,}309K & 2{,}284 $\pm$ 38 & 4{,}871 $\pm$ 337 & Load fail & Load fail \\
\bottomrule
\end{tabular}
\end{table}

\FloatBarrier
\subsection{On-Device Measurement Implementation Details}
\label{app:on-device-details}

Table~\ref{tab:device-counts} lists the run counts underlying the UCI HAR device summaries.

\begin{table}[!htbp]
\centering
\small
\caption{Number of UCI HAR runs contributing to the latency and energy summaries in Table~\ref{tab:on-device}. A dash denotes no reported measurement.}
\label{tab:device-counts}
\begin{tabular}{@{}lrr@{}}
\toprule
Model & Phone & Smartwatch \\
\midrule
microHAR Lite-2F & 9 & 5 \\
microHAR Lite-2B & 5 & 5 \\
microHAR Lite & 5 & 5 \\
microHAR PAA & 8 & 6 \\
microHAR Wide & 8 & 5 \\
microHAR without PAA & 8 & 5 \\
TinierHAR & 8 & 6 \\
MicroBi-ConvLSTM & 9 & 4 \\
MLP-Mixer & 7 & --- \\
TinyHAR (GRU/FC) & 5 & --- \\
MobileNet 1D & 5 & --- \\
XTinyHAR (standalone) & 5 & --- \\
TCN & 5 & --- \\
DeepConvLSTM & 5 & --- \\
\bottomrule
\end{tabular}
\end{table}

The artifact retains normalized per-run energy and latency, source filenames, and row numbers in \texttt{data/device\_\allowbreak runs.csv}. Earlier phone logs require the firmware current-unit correction described below; two early records without a current-integration estimate are excluded. For TCN, the table uses the later five-run session documented in the saved measurement summary; three earlier runs are excluded. The retained summaries apply no statistical outlier filter.

The Android and Wear OS apps share code for inference, battery sampling, benchmark control, and CSV logging. The implementation files are \texttt{OnnxBenchmark}, \texttt{BatteryProbe}, \texttt{BenchmarkRunner}, and \texttt{CsvLogger}. Battery state (\texttt{CURRENT\_\allowbreak NOW}, voltage, temperature) is sampled once per second during both phases. Each app appends one row per (model, run) to a CSV in device storage, logging phase durations, battery telemetry, temperatures, latency statistics, and both energy estimates; the full schema ships with the released artifacts.

On the Samsung Galaxy S9, we retain the charge-counter estimate as a consistency check on current integration. The charge counter's approximately 1~mAh resolution limits its precision over a five-minute phase. Typical idle current on the phone was approximately 200~mA, with an inference-related increase of approximately 450~mA. On the watch, idle current was approximately 126~mA and the increase was approximately 35~mA. The smaller increase relative to the watch's idle current may make its estimates more sensitive to fluctuations in background consumption.

The watch's charge counter reported no detectable change during the measurement interval for any evaluated model. Consequently, the charge-counter method returned zero-valued energy estimates. These values indicate insufficient measurement resolution, rather than zero inference energy; we therefore report estimates obtained through current integration for the watch.

The tested Samsung Galaxy S9 firmware reports \texttt{BATTERY\_\allowbreak PROPERTY\_\allowbreak CURRENT\_\allowbreak NOW} in milliamperes rather than the microamperes specified by the Android API~\cite{android_batterymanager}. For each measurement, \texttt{BenchmarkRunner} converts the inference-phase charge-drain rate from $\mu$Ah/s to an average current in $\mu$A by multiplying by 3600. It divides this estimate by the mean magnitude of the raw current readings to select a unit-conversion factor: 1000 for ratios above 30, 0.001 for ratios below 0.033, and 1 otherwise. If the mean current reading or counter-derived current is non-positive, the implementation defaults to 1. The factor is recorded as \texttt{current\_\allowbreak now\_\allowbreak scale}. The Galaxy S9 measurements used a factor of 1000. On the TicWatch S2, the undetectable charge-counter change triggers the default factor of 1; the charge counter therefore does not independently verify the watch's current unit.

\subsection{Reproducibility Information}
\label{app:reproducibility}

\textbf{Software environment}: Python 3.9.13; PyTorch 2.8 (CUDA 12.8); ONNX 1.19.1; ONNX Runtime 1.16.3 (CPU EP); Android Gradle Plugin 8.2.2 and Kotlin 1.9.22 for the mobile apps. The artifact script \texttt{count\_\allowbreak macs.py} counts MACs using PyTorch's \texttt{torch.utils.flop\_\allowbreak counter}.

\textbf{Training hardware}: NVIDIA RTX 5090 Laptop GPU; CUDA 12.8.

\textbf{Mobile measurement hardware}: Samsung Galaxy S9 (Snapdragon 845, Android 10) and TicWatch S2 (Snapdragon Wear 2100, Wear OS 2.x).

\textbf{Random seeds}: We use $\{42, 123, 456, 789, 2024\}$ for the nineteen multi-seed UCI HAR models and all nine models in each PAMAP2 configuration. The separate single-seed experiments use seed 42. The seed controls weight initialization and data-loader order. Subject-to-fold assignment is deterministic. Seed-level variability is characterized in Section~\ref{subsec:threats}.

\textbf{Entry points}:
\begin{itemize}
\item \texttt{python run.py --model <name> --dataset uci\_\allowbreak har}: runs training and evaluation for the specified registered model.
\item \texttt{python package.py --model <name> --dataset uci\_\allowbreak har --checkpoint <path>}: exports a saved trained model and records checkpoint provenance and an FP32 export-agreement check. This export check has not been applied to the model files used in the reported device measurements.
\item \texttt{./gradlew :app:installDebug}, \texttt{./gradlew :wear:installDebug}: builds and installs the Android and Wear OS benchmarking apps.
\end{itemize}

\textbf{Data.} UCI HAR~\cite{anguita2013public} and
PAMAP2~\cite{PAMAP2} are publicly available from the UCI
Machine Learning Repository. Dataset selection, preprocessing,
and windowing procedures are described in Section~\ref{subsec:dataset}.

\endgroup
\end{document}